\pdfoutput=1

\PassOptionsToPackage{table}{xcolor}
\documentclass[10pt,twocolumn,letterpaper]{article}

\ifdefined\pdfsuppressptexinfo \pdfsuppressptexinfo=-1 \fi

\usepackage[pagenumbers]{cvpr}

\makeatletter
\@ifpackageloaded{lineno}{%
  \ifdefined\IfFormatAtLeastTF
    \IfFormatAtLeastTF{2025-06-01}{%
      \AddToHook{build/column/before}{%
        \protected@write\@auxout{}{%
          \string\def\string\@LN@column{\if@firstcolumn2\else1\fi}%
        }%
      }%
    }{}%
  \fi
}{}
\makeatother

\def\confName{CVPR}
\def\confYear{2027}

\usepackage{multirow}
\usepackage{algorithm}
\usepackage{algpseudocode}
\usepackage{comment}
\usepackage[normalem]{ulem}
\usepackage{tikz}

\usepackage{amsmath,amsfonts,bm}

\def\eqref#1{equation~\ref{#1}}

\def\1{\bm{1}}

\DeclareMathAlphabet{\mathsfit}{\encodingdefault}{\sfdefault}{m}{sl}
\SetMathAlphabet{\mathsfit}{bold}{\encodingdefault}{\sfdefault}{bx}{n}

\definecolor{cvprblue}{rgb}{0.21,0.49,0.74}
\usepackage[pagebackref,breaklinks,colorlinks,allcolors=cvprblue]{hyperref}

\definecolor{beforered}{HTML}{D62728}
\definecolor{aftergreen}{HTML}{2CA02C}

\usepackage{indentfirst}
\makeatletter
\renewcommand\paragraph{\@startsection{paragraph}{4}{\parindent}%
  {3.25ex \@plus1ex \@minus.2ex}%
  {-1em}%
  {\normalfont\normalsize\bfseries}}
\makeatother

\newcommand{\methodname}{ReAgent}

\definecolor{tabfirst}{rgb}{1.00, 0.70, 0.70}
\definecolor{tabsecond}{rgb}{1.00, 0.85, 0.70}
\definecolor{tabthird}{rgb}{1.00, 1.00, 0.70}

\newcommand{\cellone}{\cellcolor{tabfirst}}
\newcommand{\celltwo}{\cellcolor{tabsecond}}
\newcommand{\cellthree}{\cellcolor{tabthird}}

\newcommand{\relanchor}[2]{%
    \begingroup
    \setlength{\fboxsep}{2pt}%
    \fbox{#1\,{\scriptsize(#2)}}%
    \endgroup
}

\definecolor{heatblue}{rgb}{0.129, 0.137, 0.839}
\definecolor{heatmagenta}{rgb}{1.000, 0.000, 0.937}
\definecolor{heatgray}{rgb}{0.502, 0.502, 0.502}

\DeclareRobustCommand{\heatbox}{%
    \tikz[baseline=-0.5ex]\draw[heatmagenta, line width=0.8pt] (0,-0.35em) rectangle (1.1em,0.35em);%
}

\newcommand{\realbaseline}{%
    \begingroup
    \setlength{\fboxsep}{0.5pt}%
    \fbox{Real @ 500}%
    \endgroup
    \xspace
}

\title{Self-Improving Agentic Data Generation} 
\author{%
Andrew Y. Guo$^{1,2*}$ \quad
Anagh Malik$^{1,2*}$ \quad
Howard Xiao$^{3*}$ \quad
Albert Y. Guo$^{1}$\\
Gordon Wetzstein$^{3}$ \quad
Kiriakos N. Kutulakos$^{1,2}$ \quad
David B. Lindell$^{1,2}$\\[0.4em]
{\normalsize $^1$University of Toronto \quad
$^2$Vector Institute \quad
$^3$Stanford University}
\\[0.4em]
    {\href{https://andrewguo.com/pub/reagent}{\textcolor{cvprblue}{\texttt{andrewguo.com/pub/reagent}}}}
    \\
}

\newcommand{\projecturl}{https://andrewguo.com/pub/reagent}

\begin{document}

\twocolumn[{%
\renewcommand\twocolumn[1][]{#1}%
\maketitle
\begin{center}
    \vspace{-2.2em}
    \captionsetup{type=figure}
    \includegraphics[width=\textwidth]{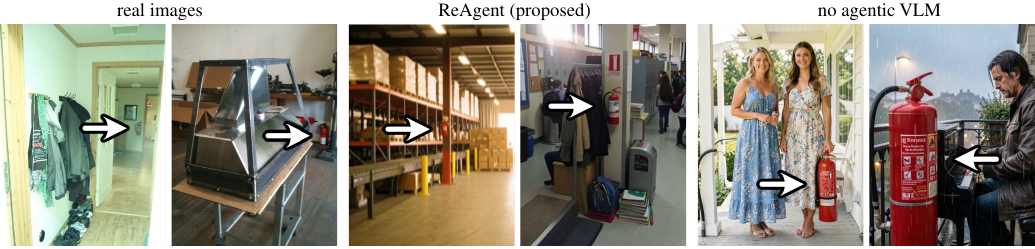}
    \captionof{figure}{\textbf{\methodname{}} uses a vision--language model (VLM) agent to generate labeled synthetic training images with a text-to-image model and a task-specific annotation model.
    Using a small set of labeled real images, the agent iteratively improves a synthetic image dataset by analyzing failures of a task-specific student vision model and previously generated images.
    Above, we compare real images from a target domain (left) with images generated by \methodname{} (middle) and a prior data generation baseline~\cite{gendataagent} (right).
    The synthetic images train a student model to detect fire extinguishers (indicated by arrows).
    Images generated by \methodname{} more faithfully match the object scale, scene context, and image quality of the real images than those generated by the baseline.
    \methodname{} can also be applied directly to multiple vision tasks, including classification, segmentation, and object detection.
    We show that student models trained exclusively on synthetic data from our approach (generated based on only 50 real images) can match the performance of models trained on 2000 real images.}
    \label{fig:teaser}
\end{center}

}]

{\renewcommand{\thefootnote}{\fnsymbol{footnote}}%
\footnotetext[1]{Equal contribution.}}

\begin{abstract}
We introduce \methodname, an agentic framework that generates synthetic training data through a self-improving feedback loop. 
From as few as 50 labeled target-domain images, our approach generates a growing set of annotated visual examples tailored to improve the performance of a student model on a specific vision task.
Our key insight is that a small dataset of real images can describe a target domain and provide a source of feedback for data generation. 
We use a vision–language agent to analyze the student’s failures on these images, identify gaps in the synthetic data distribution, and iteratively improve its image generation prompts to target the conditions the student finds challenging. 
We also show that the same framework supports multiple tasks, including object detection, semantic segmentation, and classification. 
\methodname{} outperforms previous dataset generation techniques, and student models trained with its synthetic data (guided by only 50 real examples) can match the performance of student models trained on 2000 ($40\times$ more) real images. 
Our approach for data generation automatically turns a small set of labeled example images into an efficient, task-specific vision model.
\end{abstract}

\vspace{-1em}

\vspace{-1.0em}
\section{Introduction}
\vspace{-0.5em}
Training vision models requires collecting and annotating large datasets, which is typically tedious and labor-intensive~\cite{lin2014coco}. 
Even when images are readily available online, identifying those that are likely to improve model performance is a challenge~\cite{gadre2023datacomp,geng2024unmet}. 
While vision foundation models perform well across many perception tasks~\cite{simeoni2025dinov3,liu2024groundingdino,kirillov2023sam}, their computational cost often limits deployment on resource-constrained devices and may be unnecessary for applications that a smaller, task-specific model can handle. Here, we ask whether an AI agent, given a small number of annotated example images, can automatically synthesize the data needed to train a task-specific vision model.

Prior work generates synthetic training data for detection, segmentation, and classification~\citep{instagen,odgen,datasetdm,zhao2023x,azizi2023synthetic,he2023synthetic,trabucco2024effective,kim2024datadream,dunlap2023diversify}, often using vision and vision--language models (VLMs) to annotate, caption, or filter the generated images~\citep{zhao2023x,gendataagent,huang2026gen}.
Most existing approaches are \emph{open-loop}: they generate a dataset before training a student model and therefore cannot adapt it to the student's failures~\citep{geng2024unmet,adamkiewicz2026pretty,yuan2024realfake,fan2024scaling}.
Recently, methods have begun to close the loop by using a student model's performance to guide generation, for example by generating edited or perturbed versions of challenging training images~\cite{actgen,gendataagent,liang2025diffusioncurriculum} or generating samples from low-accuracy image classes~\cite{iois}.   
However, these methods are tailored to a specific vision task and, 
most importantly, they only consider \emph{which} images or classes the student struggles on but not \emph{why}. 
They do not identify the fine-grained visual properties---such as occlusion patterns, differences in object type or appearance, and lighting or scene conditions---that make these images challenging for the student.

\begin{figure}[t]
  \centering
  \includegraphics[width=\columnwidth]{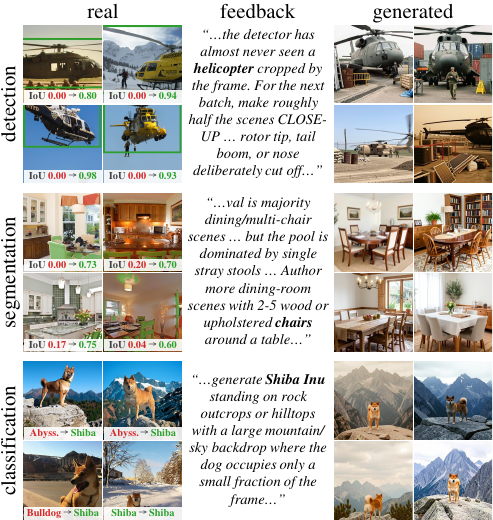}
  \caption{\textit{Best viewed zoomed in.}
  \textbf{Feedback turns student failures into targeted synthetic
  data.} Each row is one task: detection (Det.), segmentation (Seg.), or
  classification (Cls.). 
  We show real validation images where the student failed (left), followed by an excerpt of the diagnosis agent's feedback (middle), and the synthetic training images generated from this feedback (right). 
    The student never trains on the real images; training on these synthetic
    images fixes the real failures.
  The label below each image shows the student's result
  \textcolor{beforered}{before} $\rightarrow$
  \textcolor{aftergreen}{after} one feedback iteration.
  }
  \label{fig:feedback_iterations}
  \vspace{-1em}
\end{figure}

We propose \textbf{\methodname} (Fig.~\ref{fig:teaser}), an agentic framework that generates synthetic training data through a self-improving feedback loop.
Our approach is bootstrapped from a small set of labeled real images---50 in most experiments---that guide generation.
After analyzing these images, a VLM agent directs a frozen text-conditioned diffusion model and, depending on the task, an off-the-shelf annotator to produce labeled synthetic images.
A student model is then trained on \textit{only} these generated samples.
The agent then analyzes the student’s performance on the labeled real images to identify failure patterns, assesses gaps between the real and synthetic data distributions, and checks whether the generated images reflect its previous instructions.
This feedback guides the next round of generation toward visual conditions that improve the student model's performance (Fig.~\ref{fig:feedback_iterations}).

We demonstrate that \methodname{} generalizes to a range of vision tasks including object detection, semantic segmentation, and image classification without modifying the framework. 
Furthermore, using guidance from only 50 labeled real images, we show that \methodname{} can be used to train student models \textit{exclusively on synthetic data} that perform on par with the same models trained on 2000 ($40\times$ more) real images.
Our approach also outperforms prior dataset generation methods~\citep{gendataagent} across multiple tasks, with up to 25\% and 60\% gains on detection and segmentation respectively. 
We further study how student performance scales with real and synthetic data, comparing the value of generating more synthetic images against that of collecting more real ones.
Finally, we show that \methodname{} extends to real-world applications where even foundation models struggle and no explicit annotator is available. 
Specifically, we apply \methodname{} to industrial defect detection using a small set of labeled real images~\citep{zou2022spot,hu2024anomalydiffusion,bergmann2019mvtec} and an inpainting-based generation approach that automatically determines annotations.

\section{Related Work}

Our work builds on previous agentic frameworks for computer vision and synthetic data generation, as well as data generation methods guided by feedback from a downstream model.

\begin{figure*}[t]
  \centering
  \begin{minipage}[t]{0.49\textwidth}
    \vspace{0pt}
    \centering
    \includegraphics[width=\linewidth]{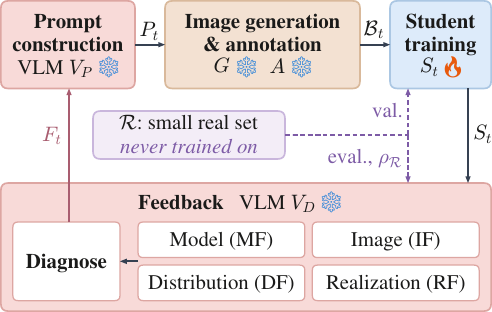}
  \end{minipage}\hfill
  \begin{minipage}[t]{0.49\textwidth}
    \vspace{0pt}
    \setlength{\intextsep}{0pt}
    \begin{algorithm}[H]
    \caption{\methodname{}}
    \label{alg:agentic_data_generation}
    \fontsize{7.75pt}{9.75pt}\selectfont
    \begin{algorithmic}[1]
      \State $\rho_{\mathcal{R}} \gets \Call{Analyze}{V_P, \mathcal{R}, \Phi}$
        \Comment{Sec.~\ref{sec:method_setup}}
      \State $\mathcal{D}_0 \gets \emptyset$; $F_0 \gets \emptyset$
    
      \For{$t = 1,\ldots,T$}
        \State $P_t \gets \Call{ConstructPrompts}{V_P, F_{t-1}, \rho_{\mathcal{R}}}$
          \Comment{Sec.~\ref{sec:method_prompts}}
        \State $\mathcal{B}_t \gets \Call{GenerateImages}{G, A, P_t, N}$
          \Comment{Sec.~\ref{sec:method_generation}}
        \State $\mathcal{D}_t \gets \mathcal{D}_{t-1} \cup \mathcal{B}_t$
        \State $S_t \gets \Call{Train}{S_0, \mathcal{D}_t, \mathcal{R}}$
          \Comment{Sec.~\ref{sec:method_training}}
        \State $F_t^{\mathrm{MF}} \gets
          \Call{ModelFeedback}{V_D, S_t, \mathcal{R}, \Phi}$
          \Comment{Sec.~\ref{sec:method_feedback}}
        \State $F_t^{\mathrm{IF}} \gets
          \Call{ImageFeedback}{V_D, S_t, \mathcal{R}}$
        \State $F_t^{\mathrm{DF}} \gets
          \Call{DistributionFeedback}{V_P, V_D, \mathcal{D}_t, \rho_{\mathcal{R}}, \Phi}$
        \State $F_t^{\mathrm{RF}} \gets
          \Call{RealizationFeedback}{V_D, F_{t-1}, P_t, \mathcal{B}_t}$
        \State $F_t \gets \Call{Diagnose}{V_D, F_t^{\mathrm{MF}}, F_t^{\mathrm{IF}},
          F_t^{\mathrm{DF}}, F_t^{\mathrm{RF}}}$
      \EndFor
      \State \Return $S_T$
    \end{algorithmic}
    \end{algorithm}
  \end{minipage}
  
\caption{\textbf{\methodname{} overview.}
The data generation loop (left) and pseudocode (right) comprise four phases.
During \textbf{prompt construction}, agent $V_P$ uses previous feedback and the real-set distribution $\rho_{\mathcal{R}}$ of fixed image properties $\Phi$ (e.g., object size and occlusion) to write prompts $P_t$.
During \textbf{image generation and annotation}, the frozen generator $G$ and annotator $A$ use these prompts to produce $N$ labeled synthetic images $\mathcal{B}_t$.
During \textbf{student training}, this batch is combined with earlier batches into $\mathcal{D}_t = \bigcup_{i=1}^{t}\mathcal{B}_i$ to train the student $S_t$, optionally initialized from pretrained $S_0$.
During \textbf{feedback}, agent $V_D$ combines model, image, distribution, and realization feedback of the student and generated data into $F_t$, guiding the next round of prompt construction (Sec.~\ref{sec:method_feedback}).
The real set $\mathcal{R}$ supports only analysis, validation, and feedback, never student training.}

  \vspace{-1em}
  \label{fig:method}
\end{figure*}

\vspace{-1em}

\paragraph{Agentic frameworks for computer vision.}
Recent advances in Large Language Models (LLMs) have accelerated the development of agentic frameworks that reason over context, plan toward goals, act by invoking tools, and, in multi-agent settings, coordinate with one another~\citep{weiss1999multiagent,wang2024survey,plaat2025agentic,wei2026agentic,yarmohammadtoosky2026llm}.
These frameworks have been applied across vision and graphics tasks~\citep{yao2025survey}, including visual reasoning~\citep{visprog,mmreact,chen2023large,vlagent}, visual search~\citep{wu2024v, minio3, deepeyes}, perception~\citep{zhu2025segagent, vipact}, inverse graphics~\citep{viga,seig}, and 3D scene generation and editing~\citep{scenecraft,scenethesis,agentic3dspatial, huang2024blenderalchemy}.
Most of these systems use fixed prompts, tools and workflows at inference time and do not improve from past inputs. 
In contrast, self-improving agentic systems~\citep{karpathy2026autoresearch,zhang2026self,weng2026harness,chen2026recursive,ren2026self,hu2025adas} use evaluation and execution feedback to persistently update their prompts, workflows, code, or training procedure, so that improvements accumulate across iterations.
We bring this self-improving paradigm to synthetic data generation for training task-specific vision models, where the feedback comes from the performance of the student being trained.

\vspace{-1em}

\paragraph{Synthetic data for training efficient vision models.}
Visual generative models have enabled scalable synthetic data generation for detection~\citep{instagen,odgen,chen2024geodiffusion,wang2024detdiffusion,lin2023explore}, segmentation~\citep{datasetdm,zhao2023x,xie2025mosaicfusion,zhang2021datasetgan,wu2023diffumask}, and classification~\citep{azizi2023synthetic,wang2024enhance,xuan2023distilling}.
Such datasets can support training efficient, task-specific vision models when target-domain data and labels are scarce.
Most of these approaches operate in an open loop, generating and filtering a dataset before the downstream model is trained.
Such data, produced without feedback from the model that will consume it, often significantly underperforms real data~\citep{geng2024unmet,adamkiewicz2026pretty,ravuri2019cas}.
Recent agentic generation systems~\citep{huang2026gen,articraft,xia2026sage,yang2024idea2img} do generate feedback, but their feedback mainly evaluates the quality of the generated images or 3D content rather than downstream task performance.
Our framework instead uses feedback from the downstream model's performance on a small labeled target-domain set to guide synthetic data generation, while training the efficient task-specific model exclusively on the generated data. 

\vspace{-1.8em}

\paragraph{Feedback-guided synthetic data generation.}
Prior work has used downstream model feedback to guide synthetic data generation~\citep{tripathi2019learning,yeo2024controlled,askarihemmat2025deliberate,zhu2024bsgal,ruiz2019learning,kar2019metasim,hemmat2023feedback}, for example by conditioning on misclassified images or low-accuracy classes~\citep{actgen,iois}, or by extracting human-interpretable failure attributes once, without updating them as the model is retrained~\citep{hibug,safefix,jain2023distilling,metzen2023identification}.
Closest to our work, GenDataAgent~\citep{gendataagent} selects real examples near the model's decision boundary and uses an LLM to augment their captions to generate additional training examples, but does not analyze why the model fails.
In contrast, \methodname{} places a VLM agent in the data-generation loop, which analyzes the student's failures, gaps between real and synthetic data, and whether its previous instructions were realized. The agent repeats this process after each iteration of generation, annotation, and model training.

\vspace{-0.5em}
\section{Self-Improving Agentic Data Generation}
\label{sec:method}

\methodname{} iteratively generates training data for a task-specific student model.
At each iteration, the agent constructs prompts, generates images, trains the student, and provides feedback to guide the next iteration.

We use frozen, off-the-shelf weights for the VLMs, image generation model, and image annotation model without any fine-tuning.
Only the student model's weights are optimized.
Fig.~\ref{fig:method} and Alg.~\ref{alg:agentic_data_generation} summarize this procedure, and we provide a detailed pseudocode implementation in Sec.~\ref{sec:suppl_pseudocode}.

\subsection{Preliminaries}
\label{sec:method_setup}

\textbf{Task and inputs.}
We specify a task---e.g., object detection, semantic segmentation, or image classification---and target classes $\mathcal{C}$.
\methodname{} takes five inputs:
\begin{enumerate}[label=(\roman*), leftmargin=2em, labelsep=0.4em,
  topsep=2pt, itemsep=1pt, parsep=0pt, partopsep=0pt]
  \item \textit{Real data} $\mathcal{R}=\{(x_i,y_i)\}_{i=1}^{n}$: a small set of target-domain images with boxes, masks, or class labels for $\mathcal{C}$, depending on the task.
  \item \textit{Generator} $G$: a frozen text-to-image model.
  \item \textit{Annotator} $A$: a frozen foundation model that labels generated images for $\mathcal{C}$ in the same format as $y_i$.
  \item \textit{VLM agents} $V_P$ and $V_D$: a frozen prompt agent ($V_P$) for analysis and prompt construction, and a frozen diagnosis agent ($V_D$) that provides feedback.
  \item \textit{Student} $S_0$: a task-specific network that is pretrained on source data that excludes $\mathcal{C}$.
    We denote the student trained at iteration $t$ by $S_t$.
\end{enumerate}

The real set $\mathcal{R}$ is used only for analysis, validation, and feedback, and the student is only trained on synthetic data.
We report results on a separate held-out test set, disjoint from $\mathcal{R}$ and unseen by both the agents and student during data generation and training.

\textbf{Image properties.}
We define a fixed set of properties $\Phi$ once for each class.
\emph{Computed properties}, such as bounding-box size and mean intensity, come directly from an image and its label.
\emph{VLM-assessed properties}, such as occlusion, object color, lighting, and capture style, require a VLM's judgment.
We discretize each property into value ranges or categories (e.g., no, light, or heavy occlusion).
Before the first iteration, we compute $\rho_{\mathcal{R}}=\textsc{Analyze}(V_P,\mathcal{R},\Phi)$: for each property, the fraction of real images in each range or category, which guides prompt construction and feedback (Secs.~\ref{sec:suppl_properties} and~\ref{sec:suppl_analyze}).

\subsection{Prompts, Generation, Training and Feedback}

\subsubsection{Prompt Construction}
\label{sec:method_prompts}
$P_t=\textsc{ConstructPrompts}(V_P,F_{t-1},\rho_{\mathcal{R}})$ generates prompts that target conditions the student currently struggles with and that are not yet included in the generated dataset (Sec.~\ref{sec:suppl_construct_prompts}). 
$V_P$ authors scene descriptions, such as the environment, object interactions, and layout, and, separately, capture styles, such as viewpoint, lighting, scale, and image quality, informed by $\rho_{\mathcal{R}}$.
Each proposal receives a sampling weight, and each image prompt combines a sampled scene with a sampled capture style.
This split is a practical choice: a short list of capture styles is reused across many scenes rather than rewritten in every prompt, which reduces the number of tokens $V_P$ generates (Sec.~\ref{sec:suppl_prompt_tokens}). 
As the loop runs, the agent uses the previous feedback $F_{t-1}$ to change both the proposals and the sampling weights.

\subsubsection{Image Generation and Annotation}
\label{sec:method_generation}

We obtain $\mathcal{B}_t=\textsc{GenerateImages}(G,A,P_t,N)$, a batch of $N$ images labeled without human annotation (Sec.~\ref{sec:suppl_generate}).
For each sampled prompt, $G$ generates an image and $A$ labels it with task-specific labels.
Images that $A$ cannot label are discarded, and sampling continues until $\mathcal{B}_t$ holds $N$ annotated images.
The pool contains only positively annotated examples, even for classification, since the task is multi-class.

\subsubsection{Student Training}
\label{sec:method_training}

We train $S_t=\textsc{Train}(S_0,\mathcal{D}_t,\mathcal{R})$ on the accumulated synthetic pool $\mathcal{D}_t=\mathcal{D}_{t-1}\cup\mathcal{B}_t$, which holds every image generated in iterations $1$ through $t$; $\mathcal{R}$ is used only for validation.
Each round starts from the pretrained $S_0$ (Sec.~\ref{sec:suppl_train}).

\subsubsection{Feedback}
\label{sec:method_feedback}

\methodname{} analyzes the student's performance and the generated dataset with four separate feedback mechanisms (Sec.~\ref{sec:suppl_feedback}).
$V_D$ then merges their outputs into $F_t=\textsc{Diagnose}(V_D,F_t^{\mathrm{MF}},F_t^{\mathrm{IF}},F_t^{\mathrm{DF}},F_t^{\mathrm{RF}})$ (Sec.~\ref{sec:suppl_diagnose}) to guide the generation for the next round.

\begin{enumerate}[label=(\roman*), leftmargin=2em, labelsep=0.4em,
  topsep=2pt, itemsep=1pt, parsep=0pt, partopsep=0pt]
  \clubpenalty=10000
  \item \textsc{ModelFeedback} $F_t^{\mathrm{MF}}$ evaluates the student on $\mathcal{R}$ and breaks down its performance by image property in $\Phi$, identifying the conditions under which the student most needs additional training data.
  \item \textsc{ImageFeedback} $F_t^{\mathrm{IF}}$ gives $V_D$ representative failure cases from $\mathcal{R}$: image crops along with the student's predictions and the reference annotations.
    These show concrete failures, such as  unusual viewpoints or confusable backgrounds, that aggregate statistics can miss.
  \item \textsc{DistributionFeedback} $F_t^{\mathrm{DF}}$ runs \textsc{Analyze} on the synthetic pool $\mathcal{D}_t$ with the same fixed property set $\Phi$ and contrasts the resulting distribution with the real-data distribution $\rho_{\mathcal{R}}$, exposing properties that are under- or overrepresented in the generated data.
  \item \textsc{RealizationFeedback} $F_t^{\mathrm{RF}}$ compares the previous feedback $F_{t-1}$ with the prompts $P_t$ and the resulting images $\mathcal{B}_t$.
    It determines whether a requested condition was omitted during prompt construction, included in a prompt but not realized by the generator, or realized at the wrong frequency or severity.
    This prevents the agent from repeatedly issuing prompts that do not change the generated data and helps it learn effective ways to control the generation process.
\end{enumerate}

\subsection{Implementation Details}
\label{sec:method_implementation}

We use Qwen3.5-35B-A3B~\citep{qwen2026qwen35} as the prompt agent $V_P$ and Claude Sonnet 5~\citep{anthropic2026sonnet5} as the diagnosis agent $V_D$, and we compare other diagnosis agents in Sec.~\ref{sec:suppl_diagnosis_agent}.
We use FLUX.2-klein-9B~\citep{bfl2026flux2klein} as our generator.
Depending on the task, we use as our annotator either Grounding-DINO~\citep{liu2024groundingdino}, SAM 3~\citep{carion2026sam3}, or DINOv3-B~\citep{simeoni2025dinov3} for detection, segmentation, or classification, respectively.

For the student model, we use task-specific variations of Ultralytics YOLO26~\citep{jocher2026yolo26} that are pretrained on large datasets that explicitly do not include the target classes $\mathcal{C}$.
Since the student's pretrained output head excludes $\mathcal{C}$, we discard it and randomly re-initialize a head sized to the target task: a single class for detection and segmentation and ten classes for multi-class classification.
All other weights are inherited from the pretrained model.

Unless otherwise specified, we generate $250$ images for each of $T=10$ iterations.
We train each student model for $50$ epochs after the best validation loss on $\mathcal{R}$ and evaluate on the best epoch weights.
Using one NVIDIA RTX PRO 6000 Blackwell GPU, \methodname{} takes $\sim7$ hours to run $10$ complete iterations generating $250$ images per iteration.

\section{Experiments}

\label{sec:experiments}
\begin{figure*}[t]
\vspace{-1.609em}
\begin{center}
\includegraphics[width=\linewidth]{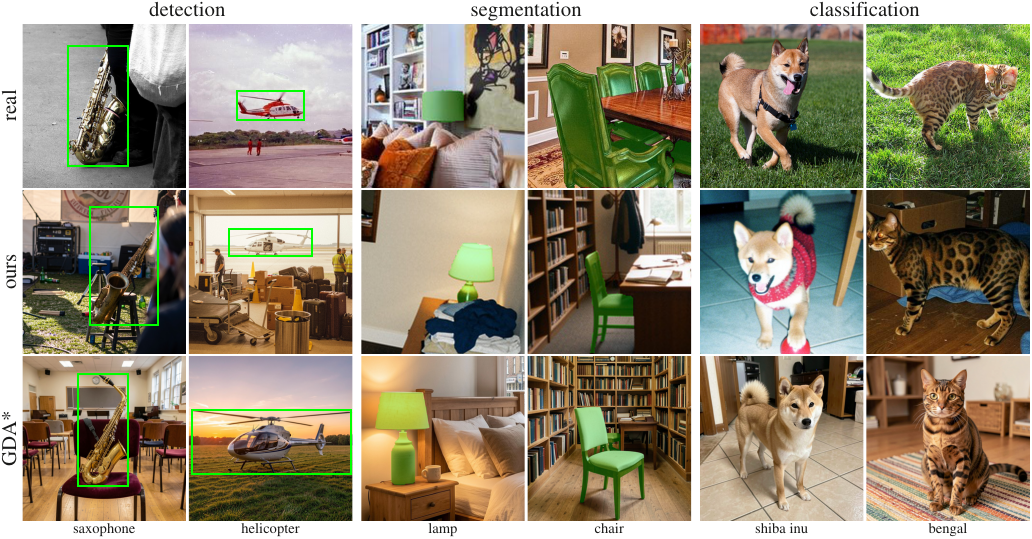}
\end{center}
\vspace{-1.609em}
\caption{
\textit{Best viewed zoomed in.} 
Real images vs.\ generated images from \methodname{} (ours) and GDA*~\citep{gendataagent} with visualized annotations.
Compared to GDA*, \methodname{}'s images are more realistic, with more natural occlusions (saxophone, lamp), lighting and composition (helicopter, chair), and more varied subject poses (shiba inu, bengal).
Both methods use the same generator, and we do not apply additional augmentations to any images, so the difference in visual quality only depends on how each method prompts the generator.}
\vspace{-1em}

\label{fig:synth_real_gap}
\end{figure*}

\begin{table}[t]
\centering
\caption{Performance vs.\ the number of real images available. \emph{Real}
indicates the performance of a student trained on the real images with $5$-fold
cross-validation. GDA*~\citep{gendataagent} and \methodname{} train on synthetic data,
using the real images only for validation and feedback, and we report the
performance of their students after the $10$th iteration, trained on $2500$ synthetic images. All
methods are evaluated on the same held-out test set. Values are mean $\pm$
std.\ dev.\ over classes and seeds, relative to the \realbaseline baseline of each
task. With only $50$ real images,
\methodname{} matches \realbaseline for detection and segmentation and 
 outperforms other methods on classification.}
\label{tab:performance_vs_real_images}
\vspace{-6pt}
\setlength{\tabcolsep}{2pt}
\renewcommand{\arraystretch}{1.1}
\resizebox{\columnwidth}{!}{%
\begin{tabular}{c|l cccc}
\toprule
& & \multicolumn{4}{c}{\bf \# real images available} \\
\cmidrule(lr){3-6}
 & \bf method & \bf 50 & \bf 100 & \bf 250 & \bf 500 \\
\midrule
\multirow[c]{3}{*}{\rotatebox[origin=c]{90}{\bf det.}}
& real & \cellthree 35.7 $\pm$ 12.0 & \cellthree 46.8 $\pm$ 21.0 & \cellthree 76.8 $\pm$ 12.4 & \celltwo \relanchor{100}{35.4 mAP} \\
& GDA* & \celltwo 81.5 $\pm$ 15.3 & \celltwo 89.2 $\pm$ 16.7 & \celltwo 94.9 $\pm$ 22.3 & \cellthree 92.6 $\pm$ 19.9 \\
& ours & \cellone 101.9 $\pm$ 8.5 & \cellone 101.6 $\pm$ 6.3 & \cellone 102.6 $\pm$ 5.8 & \cellone 105.9 $\pm$ 5.7 \\
\midrule

\multirow[c]{3}{*}{\rotatebox[origin=c]{90}{\bf seg.}}
& real & \cellthree 60.2 $\pm$ 19.2 & \celltwo 72.8 $\pm$ 15.1 & \celltwo 93.0 $\pm$ 11.4 & \celltwo \relanchor{100}{42.8 mIoU} \\
& GDA* & \celltwo 68.5 $\pm$ 24.7 & \cellthree 72.5 $\pm$ 22.2 & \cellthree 80.6 $\pm$ 15.8 & \cellthree 87.1 $\pm$ 8.5 \\
& ours & \cellone 109.9 $\pm$ 10.8 & \cellone 110.3 $\pm$ 12.3 & \cellone 112.7 $\pm$ 10.5 & \cellone 117.4 $\pm$ 11.8 \\
\midrule

\multirow[c]{3}{*}{\rotatebox[origin=c]{90}{\bf cls.}}
& real & \celltwo 80.8 $\pm$ 1.3 & \cellthree 90.3 $\pm$ 2.3 & \cellone 96.7 $\pm$ 1.4 & \cellone \relanchor{100}{91.0 acc.} \\
& GDA* & \cellthree 77.3 $\pm$ 2.2 & \celltwo 93.0 $\pm$ 1.6   & \cellthree 92.5 $\pm$ 1.2 & \celltwo 96.3 $\pm$ 0.4 \\
& ours & \cellone 94.5 $\pm$ 1.9 & \cellone 96.7 $\pm$ 1.2 & \celltwo 96.0 $\pm$ 1.4 & \cellthree 95.2 $\pm$ 1.1 \\

\bottomrule
\end{tabular}%
}
\vspace{-1.6em}
\end{table}

We evaluate \methodname{} on object detection (Objects365~\citep{shao2019objects365}), semantic segmentation (ADE20K~\citep{zhou2017ade20k}), and classification (Oxford-IIIT Pet~\citep{parkhi2012pets}), reporting mAP@50:95, foreground mIoU, and average per-class accuracy on a held-out test set that is disjoint from the real images available to any method.
None of the target classes appear in the students' pretraining data (Sec.~\ref{sec:suppl_classes}).
All real images ($\mathcal{R}$, the Real baseline's training data, and the test set) are labeled by the annotator $A$, and images it cannot label are discarded.
Scores therefore measure agreement with the annotator and exclude its own errors, which keeps the comparison between methods independent of the annotator's accuracy.
Sec.~\ref{sec:suppl_annotator_accuracy} benchmarks the annotators against the datasets' own annotations.

All methods use the same student architecture and hyperparameters. 
We report all results as a percentage of \realbaseline, the student model trained on $500$ real images, as mean $\pm$ standard deviation over $3$ seeds and the target classes ($3$ single-class tasks each for detection and segmentation, and the $10$ classes for classification).

Classification differs from the other two tasks: each Oxford-IIIT Pet image has a single label for a typically centered pet, so performance depends less on scene composition, which \methodname{}'s feedback targets, and more on fine-grained distinctions between breeds, which are limited by the generator's fidelity. 
As a result, \methodname{} shows smaller gains on classification than on detection and segmentation.

\subsection{Baselines}
\label{sec:baselines}

\textbf{Real baseline.}
The Real baseline trains the student directly on the available real images.
We run $5$-fold cross-validation over the available real images and report the mean across folds.
Each fold trains the student on $80\%$ of the images and uses the remaining $20\%$ for validation only.

\textbf{GDA* baseline.}
GenDataAgent~\citep{gendataagent} also generates synthetic training data steered by feedback from the student: it perturbs the captions of the worst-performing real images and filters the generated images by Variance of Gradients~\cite{agarwal2022vog}.
While the original work tackles only image classification, we reimplement GenDataAgent's feedback mechanism within our framework and adapt it to any task.
Our implementation, GDA*, shares our generator, annotator, captioner, student, synthetic-only training, and $250$ images per iteration, so differences in performance reflect how each method prompts the generator.
Details are in Sec.~\ref{sec:suppl_gda}.

\vspace{-0.5em}
\subsection{Performance with Limited Real Data}

Tab.~\ref{tab:performance_vs_real_images} reports performance as the real data pool grows from $50$ to $500$ images, relative to the \realbaseline baseline for each task.
Both \methodname{} and GDA* generate $2500$ synthetic images over $10$ iterations.
Neither trains on real images, using them only for validation and feedback.
We evaluate using the student from the last iteration.

\begin{figure}[!t]
  \centering
  \setlength{\tabcolsep}{2pt}
\renewcommand{\arraystretch}{1.1}
\resizebox{\columnwidth}{!}{%
\begin{tabular}{c|l ccccc}
\toprule
& & \multicolumn{5}{c}{\bf \# generated training images} \\
\cmidrule(lr){3-7}
 & \bf method & \bf 500 & \bf 1500 & \bf 2500 & \bf 3500 & \bf 4500 \\
\midrule

\multirow[c]{2}{*}{\rotatebox[origin=c]{90}{\bf det.}}
& GDA* & \celltwo 53.3 $\pm$ 14.6 & \celltwo 74.7 $\pm$ 14.5 & \celltwo 81.5 $\pm$ 15.3 & \celltwo 84.9 $\pm$ 17.5 & \celltwo 86.5 $\pm$ 16.1 \\
& ours & \cellone 72.8 $\pm$ 14.6 & \cellone 94.2 $\pm$ 8.5 & \cellone 101.9 $\pm$ 8.5 & \cellone 104.8 $\pm$ 6.0 & \cellone 112.5 $\pm$ 5.4 \\
\midrule

\multirow[c]{2}{*}{\rotatebox[origin=c]{90}{\bf seg.}}
& GDA* & \celltwo 58.4 $\pm$ 20.8 & \celltwo 70.2 $\pm$ 18.0 & \celltwo 68.5 $\pm$ 24.7 & \celltwo 65.8 $\pm$ 28.1 & \celltwo 61.7 $\pm$ 29.1 \\
& ours & \cellone 88.8 $\pm$ 14.6 & \cellone 104.7 $\pm$ 8.8 & \cellone 109.9 $\pm$ 10.8 & \cellone 113.6 $\pm$ 9.7 & \cellone 116.7 $\pm$ 10.5 \\
\midrule

\multirow[c]{2}{*}{\rotatebox[origin=c]{90}{\bf cls.}}
& GDA* & \celltwo 84.0 $\pm$ 1.1 & \celltwo 80.8 $\pm$ 1.3 & \celltwo 77.3 $\pm$ 2.2 & \celltwo 85.8 $\pm$ 2.7 & \celltwo 84.1 $\pm$ 1.0 \\
& ours & \cellone 84.5 $\pm$ 2.5 & \cellone 91.1 $\pm$ 3.7 & \cellone 94.5 $\pm$ 1.9 & \cellone 91.2 $\pm$ 1.6 & \cellone 94.4 $\pm$ 2.5 \\

\bottomrule
\end{tabular}%
}

  \par\vspace{0.2em}
  \includegraphics[width=\columnwidth]{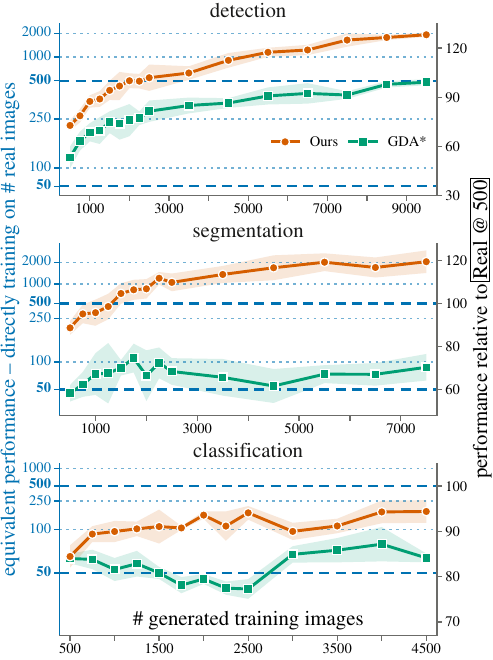}
  \vspace{-1.7em}
  \caption{\textbf{Student performance vs. num. generated training images (using 50 real examples)}.
  We compare \methodname{} and GDA*~\citep{gendataagent}.
  The methods never train on real images and use $50$ of them only for  feedback.
  Performance is relative to \realbaseline, as in Tab.~\ref{tab:performance_vs_real_images}.
  \textbf{Table:} Results are shown up to $4500$ generated images.
  \textbf{Plot:} Results are plotted beyond $4500$ for detection and segmentation.
  The left axis shows the number of real images needed to achieve the same performance.
  For segmentation and detection, \methodname{} keeps improving well past  $2500$ synthetic images (Tab.~\ref{tab:performance_vs_real_images})
  and matches a model trained on $2000$ real images. For classification, we outperform GDA*. 
}
  \label{fig:scaling_real_vs_synth}
  \vspace{-1.8em}
\end{figure}

\begin{figure*}[t]
    \vspace{-1.609em}
    \begin{center}
        \includegraphics[width=\linewidth]{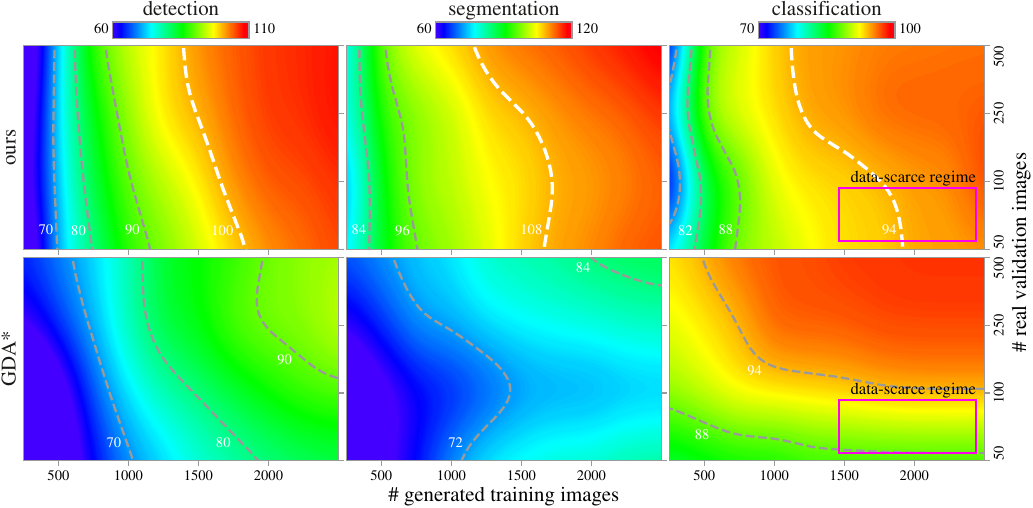}
    \end{center}
    \vspace{-1.8em}
    \caption{Student performance as a function of synthetic
        training images generated and real images available to the agent, for \methodname{} (top) and GDA*~\citep{gendataagent} (bottom). 
        Colors indicate the best performance reached with at most that many synthetic images, relative to the \realbaseline baseline, and dashed lines are iso-performance contours.
        The \textbf{white contour}
        (\methodname{}, top row) highlights one of these iso-performance levels
        and shows the trade-off between real and synthetic
        data: for the same number of synthetic images, more real images yield a
        better student, since they give the agent a more complete description of
        the target domain. However, as the contour shows, a smaller real set can be
        compensated for by generating more synthetic data.
        \methodname{} outperforms GDA* across the entire grid on
        detection and segmentation. On classification, it beats GDA* in
        the data-scarce regime of $50$--$100$ real images
        (\textcolor{heatmagenta}{\textbf{magenta boxes}}~\heatbox{}), where we
        expect it to be most useful in deployment. 
        Although GDA* outperforms \methodname{} for classification at $250$--$500$  real images, we show in Tab.~\ref{tab:perf_vs_syn_images_500} that this reverses with more synthetic data.
    }
    \vspace{-1em}
    \label{fig:real_synth_heatmap}
\end{figure*}

For detection and segmentation, \methodname{} outperforms both the real baseline and GDA* across all four real data configurations.
Importantly, with only 50 real images, \methodname{} outperforms a student given 500 real images for detection and segmentation.
This indicates that \methodname{} combined with a small quantity of real images can generate effective training data for the target domain.

GDA* steers generation by using an LLM to perturb captions of real images on which the student performs worst, but its generated images tend toward clean, idealized scenes. 
In contrast, \methodname{} links student failures to specific image properties, and its outputs better reflect the clutter, occlusion, and lighting of real images (Fig.~\ref{fig:synth_real_gap}). 
We see the strongest benefits of \methodname{} over GDA* for detection and segmentation (Tab.~\ref{tab:performance_vs_real_images}).

\subsection{Scaling Synthetic Data}

\textbf{Performance with increased synthetic data.}
Fig.~\ref{fig:scaling_real_vs_synth} reports performance as the synthetic pool grows beyond the $2500$ images of Tab.~\ref{tab:performance_vs_real_images}, with only $50$ real images available for analysis and feedback.
Its bottom panel extends generation to as many as $9500$ synthetic images and the Real baseline to $2000$ real images ($1000$ for classification), the most available for our target classes in their task-specific datasets.
\looseness=-1

On detection and segmentation, \methodname{} keeps improving with more generated images and, at the largest budgets, \textit{matches a student trained on $2000$ real images, $40\times$ as many as the agent is given}.
A curated dataset of this scale would take substantial effort to collect and annotate by hand (we extend generation with more than $50$ real images in Sec.~\ref{sec:suppl_syn_scaling_500}).
GDA* also improves on detection, but its performance remains well below \methodname{}'s, while on segmentation it stops improving after about $2000$ images.

On classification, \methodname{}'s performance plateaus after about $2500$ images, similar to the Real baseline with $100$ and with $250$ real images, while GDA* shows no consistent trend.
Such diminishing returns are not specific to synthetic data: the Real baseline also plateaus as more real images are added (Sec.~\ref{sec:suppl_real_scaling}).
Overall, these results demonstrate that \methodname{} scales better with more generated images. 
We attribute this improved performance to our feedback mechanism, which generates data targeting the student's weaknesses and verifies that its instructions were realized.

\textbf{Relationship between real and synthetic data.}
Fig.~\ref{fig:real_synth_heatmap} sweeps both budgets jointly.
For the same number of synthetic images, more real images yield a better student, since the agent uses the real set to characterize the target domain and diagnose the student's failures.
A lack of real data can nevertheless be offset by generating more synthetic data.

\methodname{} outperforms GDA* across the entire grid on detection and segmentation.
On classification, it beats GDA* with only $50$--$100$ real images, the data-scarce regime where we expect it to be most useful in deployment. 
When given more real validation images, GDA* leads on classification with fewer generated images, but \methodname{} overtakes it as more images are generated.
We discuss this in Sec.~\ref{sec:suppl_syn_scaling_500}.

\subsection{Ablations}
\label{sec:ablations}

\begin{table}[t]
\caption{Cumulative ablation study on the different sources of feedback for \methodname{}.
  The Feedback columns indicate whether each mechanism is present ($\checkmark$) or ablated (blank): RF = realization feedback, MF = model feedback, IF = image feedback, DF = distribution feedback.
  All metrics are reported relative to the \realbaseline{} baseline for that task, exactly like Tab.~\ref{tab:performance_vs_real_images}.
  We notice a substantial decrease in performance for detection and segmentation when all feedback mechanisms are turned off, indicating that our agent-driven loop improves generated data quality.}
\label{tab:ablation_3}
\vspace{-6pt}
\setlength{\tabcolsep}{2pt}
\renewcommand{\arraystretch}{1.1}
\resizebox{\columnwidth}{!}{%
\begin{tabular}{c|@{\hspace{3pt}}c@{\hspace{3.5pt}}c@{\hspace{3.5pt}}c@{\hspace{3.5pt}}c@{\hspace{3pt}}|cccc}
\toprule
& \multicolumn{4}{c|}{\bf feedback} & \multicolumn{4}{c}{\bf \# real validation images} \\
\cmidrule(lr){6-9}
& \bf RF & \bf MF & \bf IF & \bf DF & \bf 50 & \bf 100 & \bf 250 & \bf 500 \\
\midrule

\multirow[c]{5}{*}{\rotatebox[origin=c]{90}{\bf det.}}
&  &  &  &  & 75.4 $\pm$ 15.0 & 77.9 $\pm$ 12.4 & 79.3 $\pm$ 13.9 & 84.4 $\pm$ 10.9 \\
& $\checkmark$ &  &  &  & \cellthree 97.0 $\pm$ 7.4 & \cellthree 97.6 $\pm$ 4.2 & 96.7 $\pm$ 11.6 & 100.8 $\pm$ 9.4 \\
& $\checkmark$ & $\checkmark$ &  &  & 94.6 $\pm$ 4.5 &  93.0 $\pm$ 11.5 & \celltwo 100.7 $\pm$ 11.7 & \cellthree 101.4 $\pm$ 8.6 \\
& $\checkmark$ & $\checkmark$ & $\checkmark$ &  & \celltwo 98.4 $\pm$ 7.0 & \celltwo 101.6 $\pm$ 3.7 & \cellthree 99.5 $\pm$ 5.9 & \celltwo 104.7 $\pm$ 2.7 \\
& $\checkmark$ & $\checkmark$ & $\checkmark$ & $\checkmark$ & \cellone 101.9 $\pm$ 8.5 & \cellone 101.6 $\pm$ 6.3 & \cellone 102.6 $\pm$ 5.8 & \cellone 105.9 $\pm$ 5.7 \\
\midrule

\multirow[c]{5}{*}{\rotatebox[origin=c]{90}{\bf seg.}}
&  &  &  &  & 57.1 $\pm$ 7.5 & 59.7 $\pm$ 8.4 & 57.0 $\pm$ 8.8 & 62.9 $\pm$ 11.6 \\
& $\checkmark$ &  &  &  & 97.9 $\pm$ 9.1 & 103.1 $\pm$ 13.4 & 106.0 $\pm$ 10.2 & 103.2 $\pm$ 9.5 \\
& $\checkmark$ & $\checkmark$ &  &  & \celltwo 105.5 $\pm$ 10.7 & \cellthree 108.7 $\pm$ 12.4 & \cellthree 107.2 $\pm$ 15.0 & \celltwo 111.5 $\pm$ 14.4 \\
& $\checkmark$ & $\checkmark$ & $\checkmark$ &  & \cellthree 103.7 $\pm$ 13.2 & \celltwo 109.6 $\pm$ 11.0 & \celltwo 111.2 $\pm$ 10.2 & \cellthree 109.8 $\pm$ 9.1 \\
& $\checkmark$ & $\checkmark$ & $\checkmark$ & $\checkmark$ & \cellone 109.9 $\pm$ 10.8 & \cellone 110.3 $\pm$ 12.3 & \cellone 112.7 $\pm$ 10.5 & \cellone 117.4 $\pm$ 11.8 \\
\midrule

\multirow[c]{5}{*}{\rotatebox[origin=c]{90}{\bf cls.}}
&  &  &  &  & \cellthree 93.8 $\pm$ 1.2 & \cellthree 93.7 $\pm$ 1.0 & 93.6 $\pm$ 0.8 & 93.0 $\pm$ 0.7 \\
& $\checkmark$ &  &  &  & \celltwo 93.9 $\pm$ 1.5 & \celltwo 94.5 $\pm$ 0.6 & \cellthree 94.2 $\pm$ 1.3 & \cellthree 93.5 $\pm$ 0.4 \\
& $\checkmark$ & $\checkmark$ &  &  & \cellone 94.5 $\pm$ 0.6 & 92.4 $\pm$ 1.9 & \celltwo 94.3 $\pm$ 1.3 & \celltwo 94.1 $\pm$ 1.5 \\
& $\checkmark$ & $\checkmark$ & $\checkmark$ &  & 93.6 $\pm$ 1.2 & 93.6 $\pm$ 1.7 & \cellthree 94.2 $\pm$ 1.5 & 93.4 $\pm$ 1.2 \\
& $\checkmark$ & $\checkmark$ & $\checkmark$ & $\checkmark$ & \cellone 94.5 $\pm$ 1.9 & \cellone 96.7 $\pm$ 1.2 & \cellone 96.0 $\pm$ 1.4 & \cellone 95.2 $\pm$ 1.1 \\
\bottomrule

\end{tabular}%
}
\vspace{-1em}
\end{table}

Tab.~\ref{tab:ablation_3} adds the four feedback sources of \methodname{} cumulatively, starting from a configuration without any feedback (the first row of each task).
Removing all feedback consistently lowers performance on detection and segmentation, where the no-feedback configuration is the weakest at every real budget.
Adding image feedback further improves detection and makes it more consistent across classes, likely because a detector's errors are tied to individual instances, such as an unusual viewpoint, a small object, or a confusable background, which are easier to convey by showing the failures than by summarizing them.

The performance on the classification task is less sensitive to the exact feedback mechanism.
This is because Oxford-IIIT Pet images typically depict a single, centered animal, making a classifier that predicts from the image as a whole less sensitive to variations in the composition of generated scenes.
The one source that clearly helps here is distribution feedback, which matches global properties of the target domain such as scene type and capture style.
Overall, the full method matches or outperforms every partial configuration in all 12 task and budget settings.

\subsection{Annotator-Free Defect Detection}
\label{sec:inspection}

\begin{figure}[t]
  \centering
  \includegraphics[width=\columnwidth]
  {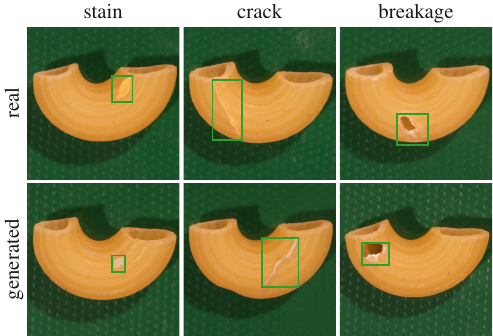}
  \caption{Real and generated defects for three of Macaroni1's six defect types.
  \methodname{} inpaints defects into normal images from the real set, which
  are plentiful. No annotator is needed as the inpainted region directly provides the bounding box label. }
  \label{fig:inspection_qualitative}
  \vspace{-1.5em}
\end{figure}

We further explore how \methodname{} can be applied to real-world settings where even foundation models struggle to provide reliable annotations.

\textbf{Setup.}
In many industrial inspection tasks, normal product images are plentiful but defective ones are scarce, and even strong VLMs cannot reliably label defects.
We apply \methodname{} to VisA~\citep{zou2022spot}, a widely used industrial-inspection benchmark of real product photographs with real defects. 

\begin{table}[t]
\centering
\caption{Defect detection on VisA~\citep{zou2022spot} Macaroni1, in AP$_{50}$ on the same held-out test set for every method.
\emph{Left:} performance versus the number of real validation images, with $1{:}10$ defective:normal images.
\emph{Real} trains directly on a separate training set of real images equal in size to the validation set.
\emph{Ours} trains only on $1{,}000$ generated images. 
\emph{Ours + real} combines  generated images from \emph{ours} with real training  images from \emph{real}.
\emph{Right:} defect detection performance of off-the-shelf models, motivating our annotator-free synthesis as even strong VLMs cannot reliably detect defects.
}
\label{tab:visa_lowshot}
\vspace{-6pt}
\setlength{\tabcolsep}{4pt}
\setlength{\aboverulesep}{0pt}
\setlength{\belowrulesep}{0pt}
\renewcommand{\arraystretch}{1.25}
\resizebox{\columnwidth}{!}{%
\begin{tabular}{l*{3}{w{c}{2.8em}}|cc}
\toprule
& \multicolumn{3}{c|}{\bf \# real validation images} & \multicolumn{2}{c}{\bf zero-shot } \\
\cmidrule(lr){2-4}\cmidrule(lr){5-6}
\bf method & \bf 55 & \bf 110 & \bf 275 & \bf detector & \bf score \\
\midrule
real        & \cellthree 19.2 & \cellthree 37.2 & \cellthree 45.2 & GPT-6.1 Sol & \cellone  39.4 \\
ours        & \celltwo 35.8   & \celltwo 45.3   & \celltwo 52.1   & Sonnet 5.5  & \celltwo  29.1 \\
\cmidrule(lr){1-4} 
ours + real & \cellone 49.8   & \cellone 53.5   & \cellone 55.8   & Qwen 3.5    & \cellthree 2.0 \\
\bottomrule

\end{tabular}%
}
\vspace{-1em}
\end{table}

\textbf{Annotator-free data generation.}
We demonstrate that \methodname{} can be applied to tasks where there is no good annotator.  
Rather than generating complete images, \methodname{} locally edits real normal images, preserving the product and scene while synthesizing only the rare defect.
\methodname{} prompts the generator to inpaint a defect inside a specific mask, and the box label is drawn around the changed pixels (Fig.~\ref{fig:inspection_qualitative}).
Unlike in our main experiments, no annotator $A$ is needed, and the rest of the feedback loop is unchanged.

\textbf{Results.}
We compare against training on the real images directly.
\methodname{} outperforms the real baseline at every real-image budget (Tab.~\ref{tab:visa_lowshot}, left), and combining the generated images with the real ones (ours + real) improves performance further, suggesting \methodname{} can complement an existing real training set.

\textbf{Why generate rather than annotate?}
Tab.~\ref{tab:visa_lowshot} (right) shows that annotator-free generation is crucial---even strong foundation models are unreliable for defect detection and would introduce substantial label noise as an annotator.
VLMs such as Sonnet 5.5~\citep{anthropic2026sonnet55}, GPT-6.1 Sol~\citep{openai2026gpt61sol}, and Qwen 3.5~\citep{qwen2026qwen35} are not trained for precise localization, and they tend to flag numerous false positives on normal images and draw loose bounding boxes around real defects.

\section{Discussion}
\label{sec:conclusion}
\vspace{-0.2em}
\methodname{} demonstrates that, when target-domain data is scarce, even a handful of real
images can provide a powerful description of the target domain. 
When combined with VLM agents and generative models, these few real examples can bootstrap the generation of a much larger and more useful labeled training set.
This makes the approach particularly useful when collecting and annotating additional target-domain data is difficult, but generation and training compute are available.
We see important implications of this work as VLM agents and generative models continue to improve. 
Beyond specific downstream applications, an extension of our approach could also support the more general task of image distribution matching in generative models.

While these results are encouraging, \methodname{} has a few limitations. 
First, it runs offline: the real set is fixed and the data budget is set in
advance to enable quantitative comparison. 
A natural extension is to let the agent decide how much data to generate and when to update the student as new target-domain data arrives, turning \methodname{} into an active,
continual learner rather than a one-shot distillation procedure. 
Second, the agent's
agency is limited. It shapes the data mainly by prompting a frozen
generator, which does not always follow the prompt. 
Expanding its action space to include more direct control over generation, image-level
edits and augmentation, and the training recipe would let the agent act on feedback more precisely. 
Finally, \methodname{} assumes that the generator can depict the target domain and that the annotator labels it correctly, which we discuss further in Sec.~\ref{sec:suppl_assumptions}. 
These assumptions could be relaxed by applying stronger augmentations after annotation to label images that are difficult for the annotator,
or by generating labeled images by construction, as in Sec.~\ref{sec:inspection}.

Overall, our results point toward a future in which training data is generated adaptively to meet a model's evolving needs, reducing reliance on large, manually annotated datasets.

\section*{Acknowledgements}

DBL and KNK acknowledge support from NSERC through the RGPIN program. 
DBL also acknowledges support from NSERC through the Alliance Advantage program, as well as from the Canada Foundation for Innovation, the Ontario Research Fund, and the Digital Research Alliance of Canada.

{
    \small
    \bibliographystyle{ieeenat_fullname}
    \bibliography{main}
}

\clearpage
\newpage
\twocolumn[
  \centering
  \Large
  \textbf{\thetitle}\\
  \vspace{0.5em}Supplementary Material \\
  \ifdefempty{\projecturl}{}{
    \vspace{0.6em}{\normalsize \setlength{\fboxsep}{5pt}\setlength{\fboxrule}{0.8pt}%
    \fcolorbox{cvprblue}{cvprblue!8}{\textbf{\color{cvprblue!70!black}Interactive
    examples are available on our project website:
    \expandafter\url\expandafter{\projecturl}}}}\\%
  }
  \vspace{1.0em}
]

\setcounter{section}{0}
\setcounter{figure}{0}
\setcounter{table}{0}
\renewcommand{\thesection}{S\arabic{section}}
\renewcommand{\thefigure}{S\arabic{figure}}
\renewcommand{\thetable}{S\arabic{table}}
\renewcommand{\theHsection}{S\arabic{section}}
\renewcommand{\theHfigure}{S\arabic{figure}}
\renewcommand{\theHtable}{S\arabic{table}}

\section*{Notation}

{\footnotesize
\setlength{\tabcolsep}{4pt}
\renewcommand{\arraystretch}{1.12}
\noindent\begin{tabular}{@{}>{\raggedright\arraybackslash}p{0.27\columnwidth}
                         >{\raggedright\arraybackslash}p{0.69\columnwidth}@{}}
\toprule
\textbf{Symbol} & \textbf{Meaning} \\
\midrule
$\mathcal{C}$ & target classes ($1$ for detection and segmentation, $10$ for classification) \\
$\mathcal{R}=\{(x_i,y_i)\}$ & small labeled real set, used only for analysis, feedback, and validation, never for training \\
$\Phi$ & image properties, fixed per class (Sec.~\ref{sec:suppl_properties}) \\
$\rho_{\mathcal{R}}$ & fraction of real images in each option of each property of $\Phi$ (Sec.~\ref{sec:suppl_analyze}) \\
$V_P$ & prompt agent (Qwen3.5-35B-A3B) \\
$V_D$ & diagnosis agent (Claude Sonnet 5 unless stated otherwise) \\
$G$ & image generator (FLUX.2-klein-9B) \\
$A$ & annotator (Grounding-DINO, SAM~3, or DINOv3-B for detection, segmentation, or classification) \\
$S_0$ & pretrained student, with a re-initialized head \\
$S_t$ & student trained at iteration $t$ \\
$T$, $N$ & number of iterations ($10$) and of images generated per iteration ($250$) \\
$s_i$, $w_i$ & scene description and its sampling weight (Sec.~\ref{sec:suppl_construct_prompts}) \\
$c_j$, $u_j$ & capture style and its sampling weight (Sec.~\ref{sec:suppl_construct_prompts}) \\
$P_t$ & weighted image prompts of iteration $t$ \\
$\mathcal{B}_t$ & labeled images generated in iteration $t$ \\
$\mathcal{D}_t$ & all generated images up to iteration $t$, the student's training set \\
$F_t^{\mathrm{MF}}$, $F_t^{\mathrm{IF}}$, \newline $F_t^{\mathrm{DF}}$, $F_t^{\mathrm{RF}}$ & model, image, distribution, and realization feedback (Sec.~\ref{sec:suppl_feedback}) \\
$F_t$ & instructions from \textsc{Diagnose} for the next \textsc{ConstructPrompts} (Sec.~\ref{sec:suppl_diagnose}) \\
\bottomrule
\end{tabular}
\par}
\vspace{0.5em}

\section{Pseudocode}
\label{sec:suppl_pseudocode}

This section details each function of Alg.~\ref{alg:agentic_data_generation},
using the notation of Sec.~\ref{sec:method}, summarized in the notation table
above. Our project website walks through one iteration of
Alg.~\ref{alg:agentic_data_generation} step by step, with the inputs and
outputs of every function for a detection run.

\subsection{\texorpdfstring{\textsc{Analyze}}{Analyze}}
\label{sec:suppl_analyze}

Before the loop, we run $\rho_{\mathcal{R}}=\textsc{Analyze}(V_P,\mathcal{R},\Phi)$
on all images in $\mathcal{R}$. Each property in $\Phi$ (Sec.~\ref{sec:suppl_properties}) has a small set of
discrete options, and we assign every image one option per property. For a
computed property, we compute its value from the image and its label and pick
the value range it falls in (e.g., dark, mid, or bright for mean intensity). 
For a VLM-assessed property, $V_P$ receives the image, the property as a
question, and its options as answers, and picks one answer. 
For example, in the case of occlusion, 
we ask $V_P$  ``How occluded is the fire extinguisher by other objects in the
scene?'', with the options ``not occluded'', ``less than 50\% occluded'', and
``more than 50\% occluded''. The output of \textsc{Analyze} is  $\rho_{\mathcal{R}}$, the fraction of images
assigned to each option of each property.

\subsection{\texorpdfstring{\textsc{ConstructPrompts}}{ConstructPrompts}}
\label{sec:suppl_construct_prompts}

$P_t=\textsc{ConstructPrompts}(V_P,F_{t-1},\rho_{\mathcal{R}})$ creates the image
prompts for iteration $t$ from two separate calls to $V_P$.
\textsc{WriteScenes}$(V_P,F_{t-1})$ asks $V_P$ for a list of scene descriptions
$s_i$, such as the environment, object interactions, and layout, based on the
feedback $F_{t-1}$. \textsc{WriteStyles}$(V_P,F_{t-1},\rho_{\mathcal{R}})$ asks
$V_P$ for a list of about $20$ capture styles $c_j$, based on $F_{t-1}$ and
$\rho_{\mathcal{R}}$. A capture style is a short phrase that describes only how
the photograph was taken, such as viewpoint, lighting, scale, and image quality,
and ends in a word like ``of'' so that a scene can follow it (e.g., ``Grainy
high-ISO phone photo of''). In each call, $V_P$ also gives every item a sampling
weight, $w_i$ for scene $s_i$ and $u_j$ for capture style $c_j$. Writing the
two lists separately uses fewer tokens than writing each prompt in full
(Sec.~\ref{sec:suppl_prompt_tokens}). Each prompt combines one scene
description with one capture style, and its weight is the product of their
weights. \mbox{\textsc{GenerateImages}} then samples prompts by weight
(Sec.~\ref{sec:suppl_generate}). Example prompts are shown on our project
website.

{\footnotesize
\begin{algorithmic}[1]
\Function{ConstructPrompts}{$V_P, F_{t-1}, \rho_{\mathcal{R}}$}
  \State $\{(s_i, w_i)\} \gets \textsc{WriteScenes}(V_P, F_{t-1})$
  \State $\{(c_j, u_j)\} \gets \textsc{WriteStyles}(V_P, F_{t-1}, \rho_{\mathcal{R}})$
  \State $P_t \gets \emptyset$
  \For{each scene $s_i$ and capture style $c_j$}
    \State add prompt ``$c_j$ $s_i$'' with weight $w_i u_j$ to $P_t$
  \EndFor
  \State \Return $P_t$
\EndFunction
\end{algorithmic}
}

\subsection{\texorpdfstring{\textsc{GenerateImages}}{GenerateImages}}
\label{sec:suppl_generate}

$\mathcal{B}_t=\textsc{GenerateImages}(G,A,P_t,N)$ creates $N$ labeled
training images from the prompts $P_t$. We discard generated images that $A$ cannot label.
\textsc{Augment} applies the augmentations of Sec.~\ref{sec:suppl_augmentations} after annotation as the labels do not change.

{\footnotesize
\begin{algorithmic}[1]
\Function{GenerateImages}{$G, A, P_t, N$}
  \State $\mathcal{B}_t \gets \emptyset$
  \While{$|\mathcal{B}_t| < N$}
    \State sample a prompt $p$ from $P_t$ by weight
    \State $x \gets G(p)$
    \State $y \gets A(x)$
    \If{$A$ labeled $x$}
      \State $\mathcal{B}_t \gets \mathcal{B}_t \cup \{(x, y)\}$
    \EndIf
  \EndWhile
  \State $\mathcal{B}_t \gets \textsc{Augment}(\mathcal{B}_t)$
  \State \Return $\mathcal{B}_t$
\EndFunction
\end{algorithmic}
}

\subsection{\texorpdfstring{\textsc{Train}}{Train}}
\label{sec:suppl_train}

$S_t=\textsc{Train}(S_0,\mathcal{D}_t,\mathcal{R})$ trains the student of
iteration $t$ on all synthetic images generated so far. Every iteration starts
again from the pretrained student $S_0$, with a newly initialized head, and uses
$\mathcal{R}$ only for validation and early stopping
(Sec.~\ref{sec:suppl_protocol}). We restart from $S_0$ rather than continuing
from $S_{t-1}$ to isolate the effect of the generated data. 

\subsection{Feedback Sources}
\label{sec:suppl_feedback}

\textsc{ModelFeedback} reports the student's performance on $\mathcal{R}$ for
each property option: the fraction of real objects it finds for detection, IoU
for segmentation, and accuracy for classification. Each value comes with its
change since the previous round and the number of images or objects it is based
on. \textsc{ImageFeedback} selects the real images the student fails on most.
For detection, these are the $12$ images with the largest total area of missed
objects. For segmentation, they are the $12$ images whose correct segmentation
would most raise the overall IoU. For classification, they are the $12$ pairs of
breeds the student confuses most, each shown as the misclassified images next
to real images of both breeds.
\textsc{DistributionFeedback} compares both the whole pool $\mathcal{D}_t$ and
the latest batch $\mathcal{B}_t$ with $\rho_{\mathcal{R}}$. Sec.~\ref{sec:suppl_diagnose} describes how $V_D$ uses
\textsc{RealizationFeedback}.

\subsection{\texorpdfstring{\textsc{Diagnose}}{Diagnose}}
\label{sec:suppl_diagnose}

$F_t=\textsc{Diagnose}(V_D,F_t^{\mathrm{MF}},F_t^{\mathrm{IF}},F_t^{\mathrm{DF}},F_t^{\mathrm{RF}})$
turns the four feedback sources into instructions for the next round of
\textsc{ConstructPrompts}.

$V_D$ receives $F_t^{\mathrm{MF}}$, $F_t^{\mathrm{DF}}$, and $F_t^{\mathrm{RF}}$
and  writes a comprehensive summary for the prompt agent $V_P$.
It names the scenes to keep, where the student already does well, and the scenes
to change, where the student fails or the generated data lacks a property
option. It describes them as environments, object placements, and viewpoints. 
When a weakness persists, $V_D$ uses $F_t^{\mathrm{RF}}$ to check whether the
requested change was missing from the scene descriptions or was written but not
realized by the generator.
$V_D$ also keeps a memory of what it asked for and whether it worked, which it
reads in every later round.

$F_t^{\mathrm{IF}}$ is handled in a separate call. It shows the real images the
student fails on most and asks for two short texts. 
$V_P$ reads the scene suggestions, together with $V_D$'s summary, when it
writes scene descriptions, and the capture-style suggestions when it writes
capture styles. Which capture
styles to emphasize is further decided by the student's performance on each
capture-style option. The sampling weights are not part of $F_t$, since $V_P$
decides them when it writes the prompts (Sec.~\ref{sec:suppl_construct_prompts}).

\section{Implementation Details}
\label{sec:suppl_implementation}

\subsection{Image Properties}
\label{sec:suppl_properties}

\textbf{Choosing $\Phi$.} We define $\Phi$ once per class, before any run.
Qwen3.5-35B-A3B~\citep{qwen2026qwen35} first describes real images of the class in free text, using a generic
prompt that is the same for every class. We identify
image and object properties that split the real images into clearly distinct
groups (e.g., wall-mounted vs.\ floor-standing fire extinguishers), and turn them
into closed questions with discrete answers.
We avoid
properties where most images fall into one category, and merge categories that
hold only a few percent of the real images into a neighboring category or into
``other''. Qwen3.5-35B-A3B assesses real and synthetic images with the same questions.

\textbf{Properties shared by all tasks.} We compute five properties for every
image in every task: mean intensity, sharpness (variance of the Laplacian),
noise level, resolution, and aspect ratio.
Additionally, we use a VLM to assess six capture-style properties shared by all classes: camera type (e.g., smartphone, DSLR, or surveillance
camera), visible degradations (e.g., noise, compression, motion blur, or soft
focus, possibly several at once), lighting (e.g., even, on-camera flash, low light, or
backlit), time of day, color rendering (e.g., neutral, warm or cool cast, or
monochrome), and the apparent purpose of the photograph (casual snapshot,
record shot, product photo, or editorial photo). Classification uses a slightly
different set of options for them.

\textbf{Detection.} Detection properties describe each bounding box. Three are
computed for every class: bounding box size, mean intensity inside the box, and
distance to the image border (touching, near, or interior). Occlusion by other
objects is VLM-assessed for every class. The remaining
VLM-assessed properties are specific to the class and describe the object's
type or appearance and its pose or context, e.g., whether a fire extinguisher
is wall-mounted or floor-standing, whether a helicopter is in flight or on the
ground, and whether a saxophone is being played.

\textbf{Segmentation.} Semantic segmentation merges all instances of the class
into one mask, so every segmentation property describes the whole image. The
computed properties are the fraction of the image the mask covers, mean
intensity inside the mask, the number of connected mask regions (one, two or
three, or four or more), and whether the mask touches the image border.
The VLM-assessed properties are class-specific. For every
class they include the type or subject of the most prominent instance (e.g.,
dining, office, or lounge chair). Depending on the class, they add its
material, shape, or framing, the kind of space (e.g., bedroom, office, or
gallery), or the number of instances.

\textbf{Classification.} Classification labels have no boxes or masks, so the
object-level properties above do not apply. We use only the properties shared
by all tasks, and the student's errors are additionally broken down by class.

\textbf{Full property sets.} The \hyperlink{suppl_phi_table}{image-property
table} that follows lists every property of $\Phi$ and its options.

\begin{table*}[t]
\hypertarget{suppl_phi_table}{}%
\caption*{\textbf{Image properties $\Phi$.} Every property with its options.
For a computed property, the options are value ranges, and values outside the
outer ranges fall into the nearest one.}
\vspace{-4pt}
\footnotesize
\setlength{\tabcolsep}{3pt}
\renewcommand{\arraystretch}{1.05}
\begin{minipage}[t]{0.485\textwidth}
\begin{tabular}[t]{@{}>{\raggedright\arraybackslash}p{0.30\linewidth}
                >{\raggedright\arraybackslash}p{0.67\linewidth}@{}}
\toprule
\multicolumn{2}{@{}l}{\textbf{All tasks, computed (per image)}} \\
\midrule
mean intensity ($0$--$255$) & dark $<60$, mid, bright $\geq 140$ \\
sharpness & blurry $<700$, mid, sharp $\geq 1700$ \\
noise level ($\sigma$) & clean $<1.5$, mid, noisy $\geq 3$ \\
resolution & $<0.4$, $0.4$--$1$, $>1$ megapixels \\
aspect ratio (w/h) & tall $<0.8$, square, wide $\geq 1.25$ \\
\midrule
\multicolumn{2}{@{}l}{\textbf{Detection and segmentation, capture style (VLM, per image)}} \\
\midrule
camera type & compact, DSLR, smartphone, film, surveillance, illustration, screenshot, other \\
degradations (all that apply) & none, noise, soft focus, low resolution, compression, motion blur, smearing, desaturated, overexposed \\
lighting & bright and even, indoor ambient, mixed or uneven, low light, flash, backlit, overexposed \\
time of day & day, interior, night \\
color rendering & neutral, warm, cool, desaturated, oversaturated, monochrome \\
purpose & snapshot, documentation, editorial, commercial \\
\midrule
\multicolumn{2}{@{}l}{\textbf{Detection, computed (per box)}} \\
\midrule
box size (\% of image) & $<0.5$, $0.5$--$2$, $2$--$5$, $\geq 5$ \\
mean intensity in box & dark $<60$, mid, bright $\geq 140$ \\
distance to border & touching ($\leq 2$\,px), near ($\leq 2\%$ of the shorter side), interior \\
\midrule
\multicolumn{2}{@{}l}{\textbf{Fire extinguisher (VLM, per box)}} \\
\midrule
occlusion & none, $<50\%$, $>50\%$ \\
orientation & upright, horizontal, angled \\
mounting & wall-mounted, floor-standing, pillar-mounted, in a cabinet, vehicle-mounted \\
\midrule
\multicolumn{2}{@{}l}{\textbf{Helicopter (VLM, per box)}} \\
\midrule
occlusion & none, occluded \\
in the air & in flight, on the ground, cannot tell \\
type & military attack, military transport, police, rescue, civilian light, civilian executive, heavy lift, historic or museum, model or toy, other \\
color & gray, white, black, olive green, camouflage, red or orange, blue, yellow, bare metal, cannot tell \\
part cut off by the image border & none, rotor blades, tail boom, nose and cockpit, skids or landing gear, several \\
main rotor & spinning, level and still, drooping, not visible \\
\midrule
\multicolumn{2}{@{}l}{\textbf{Saxophone (VLM, per box)}} \\
\midrule
occlusion & none, $<50\%$, $>50\%$ \\
finish & brass or gold, silver or nickel, other, cannot tell \\
activity & being played, held but not played, resting unattended, other \\
\bottomrule
\end{tabular}
\end{minipage}\hfill
\begin{minipage}[t]{0.485\textwidth}
\begin{tabular}[t]{@{}>{\raggedright\arraybackslash}p{0.30\linewidth}
                >{\raggedright\arraybackslash}p{0.67\linewidth}@{}}
\toprule
\multicolumn{2}{@{}l}{\textbf{Segmentation, computed (per image)}} \\
\midrule
mask area (\% of image) & small, mid, large; chair: $<3.1$, $3.1$--$9.0$, $\geq 9.0$; lamp: $<0.76$, $0.76$--$1.59$, $\geq 1.59$; painting: $<1.6$, $1.6$--$3.7$, $\geq 3.7$ \\
mean intensity in mask & dark $<60$, mid, bright $\geq 140$ \\
connected mask regions & one, two or three, four or more \\
touches the border & yes (within $2\%$ of the shorter side), no \\
\midrule
\multicolumn{2}{@{}l}{\textbf{Chair (VLM, per image)}} \\
\midrule
type of the most prominent chair & dining, classroom, office or conference, armchair or lounge, stool or bench, outdoor, specialty (e.g., rocking chair, wheelchair, theater seat), other \\
material & wood, fabric upholstery, leather, metal, plastic, mixed or other \\
setting & dining room, living room, bedroom, classroom, conference room, office desk, restaurant or caf\'e, waiting room or lobby, auditorium or theater, outdoor, other \\
number of chairs & $1$, $2$--$5$, $6$--$10$, more than $10$ \\
\midrule
\multicolumn{2}{@{}l}{\textbf{Lamp (VLM, per image)}} \\
\midrule
type of the most prominent lamp & table, floor, ceiling pendant, ceiling flush, chandelier, wall sconce, desk, track, other \\
shape & drum or cylinder, dome, bell or globe, tiered or ornate, flush or recessed, novelty, industrial or minimal, torchiere, articulated task lamp, other \\
\midrule
\multicolumn{2}{@{}l}{\textbf{Painting (VLM, per image)}} \\
\midrule
subject of the most prominent painting & landscape, abstract, still life, portrait, seascape, cityscape or architecture, religious, animal, other, unclear \\
setting & bedroom, living room, other room of a home, restaurant, caf\'e or hotel, office, gallery or museum, hallway or stairwell, art or frame shop, church, other \\
number of paintings & $1$, $2$, $3$--$4$, $5$ or more \\
framing & framed, frameless, mixed or unclear \\
\midrule
\multicolumn{2}{@{}l}{\textbf{Classification, capture style (VLM, per image)}} \\
\midrule
camera type & DSLR, smartphone, compact, webcam \\
degradations (all that apply) & none, noise, soft focus, smearing, compression, low resolution \\
lighting & bright and even, low light, flash, mixed or uneven, backlit \\
time of day & day, night, dusk or dawn, interior \\
color rendering & neutral, warm, cool, saturated, muted, monochrome \\
purpose & snapshot, commercial, artistic, documentation \\
\bottomrule
\end{tabular}
\end{minipage}
\end{table*}

\subsection{Augmentations}
\label{sec:suppl_augmentations}

The generator tends to produce clean, sharp images, whereas the real images in
our target datasets often contain compression artifacts and blur. We therefore
optionally add JPEG artifacts and motion blur to the retained images.
The two augmentations are applied independently, each to a fixed fraction of
the images and with a magnitude drawn uniformly from a fixed range. Only the
augmented image is used for training.

\subsection{Student Training, Annotation, and Compute}
\label{sec:suppl_training}

All students are YOLO26n~\citep{jocher2026yolo26} (detection, semantic
segmentation, and classification variants), initialized from the pretrained
checkpoint with a re-initialized head. Inputs are $640\times640$
($224\times224$ for classification) with a batch size of 16 per GPU. All other
settings, including the optimizer and learning-rate schedule, are the
Ultralytics defaults. Training runs for at most 300 epochs and stops 50 epochs
after the best validation score on $\mathcal{R}$, with one exception
(Sec.~\ref{sec:suppl_protocol}). Annotator thresholds are the
same as for GDA* (Sec.~\ref{sec:suppl_gda}).

\subsection{GDA* Implementation Details}
\label{sec:suppl_gda}

GenDataAgent~\citep{gendataagent} was proposed for dataset augmentation in
image classification with specific generative models. We reimplement its
feedback mechanism inside our framework and call it GDA*. GDA* follows the
original algorithm. At each iteration, it
\begin{enumerate}[nosep]
    \item \emph{selects marginal samples}: the $25\%$ of real images the
    current student handles worst. For detection, images are ranked by the
    student's maximum detection confidence, and for segmentation by their
    per-image mIoU, and for classification by the student's probability for
    the correct class;
    \item \emph{captions} these images with a vision--language model and
    \emph{perturbs} the captions with an LLM, following the original protocol;
    \item \emph{generates} images from the perturbed captions;
    \item \emph{filters} the generated images by a score in the spirit of
    Variance of Gradients (VoG)~\citep{agarwal2022vog}: the variance of the
    student's prediction across three checkpoints, removing the
    lowest-scoring images; and
    \item \emph{retrains} the student.
\end{enumerate}

We make the following adaptations so that GDA* differs from \methodname{} only
in how feedback steers generation.

\textbf{Shared models.} GDA* uses the same models as \methodname{}
(Sec.~\ref{sec:method_implementation}). It uses
FLUX.2-klein-9B~\citep{bfl2026flux2klein} as the generator in place of Stable
Diffusion~\citep{rombach2022ldm}, and Qwen3.5-35B-A3B~\citep{qwen2026qwen35} to
caption marginal images. Any performance difference can therefore be
attributed to the feedback mechanism and generated prompts rather than to the underlying image generation
models.

\textbf{Annotation.} For classification, each generated image is labeled with
the class named in its prompt. Detection and segmentation require spatial
labels, so we annotate each generated image with the same annotator as
\methodname{}. For detection, Grounding-DINO~\citep{liu2024groundingdino}
labels each image, and we discard images with no target-class detection at a
confidence score $\geq 0.30$ and a text alignment score $\geq 0.25$. For
segmentation, we discard images whose SAM~3~\citep{carion2026sam3} presence
score falls below $0.5$ and binarize the masks of retained images at $0.5$.
Both SAM~3 thresholds are the defaults and were not tuned on our data.

\textbf{Training protocol.} As with \methodname{}, the student is trained
exclusively on synthetic data. Real images are used only for marginal
sampling, i.e., to identify the scenes the current student finds difficult.

\textbf{Accumulated data pool.} Rather than retraining on each iteration's
output alone, GDA* accumulates synthetic images across iterations and adds
$250$ images per iteration, matching \methodname{}.

\section{Additional Results}
\label{sec:suppl_results}

\subsection{Token Cost of Factorized Prompts}
\label{sec:suppl_prompt_tokens}

In Sec.~\ref{sec:method_prompts}, $V_P$ writes scenes and capture styles as
separate lists instead of writing each image prompt in full.
Tab.~\ref{tab:prompt_tokens} justifies this choice. A short list of capture
styles is reused across many scenes rather than restated in every prompt, so
for about the same number of output tokens, factorized construction yields
$213$ unique prompts per iteration instead of $50$, about a quarter of the
tokens per prompt. The more varied prompts also give a better student.

\begin{table}[t]
\centering
\caption{\textbf{Unified vs.\ factorized prompt construction.} Unified: the prompt agent
$V_P$ writes every image prompt in full, including its capture style. Factorized
(\methodname{}): $V_P$ writes a list of scenes and a separate list of capture styles, and
each image prompt pairs a sampled scene with a sampled capture style. For about the same
number of output tokens per iteration, factorized construction yields over $4\times$ as many
unique prompts, and the student trained on the resulting images performs better. Rel.\ perf.\
is relative to the \realbaseline baseline (mean $\pm$ std), averaged over 3 detection and 3
segmentation classes with 50 real images.}
\label{tab:prompt_tokens}
\vspace{-6pt}
\setlength{\tabcolsep}{3pt}
\renewcommand{\arraystretch}{1.1}
\small
\begin{tabular}{l ccc}
\toprule
 & \bf \# unique & \bf tokens & \bf rel. \\
\bf prompting & \bf prompts & \bf out (k) & \bf perf. (\%) \\
\midrule
unified & 50 & 7.8 & 100.3 $\pm$ 13.6 \\
factorized (\methodname{}) & 213 & 7.9 & 105.9 $\pm$ 10.5 \\
\bottomrule
\end{tabular}
\vspace{-1em}
\end{table}

\subsection{Choice of Diagnosis Agent}
\label{sec:suppl_diagnosis_agent}

We rerun \methodname{} with two other diagnosis agents $V_D$, keeping everything
else fixed (Tab.~\ref{tab:diagnosis_agent}).
With Qwen3.5-35B-A3B~\citep{qwen2026qwen35} as $V_D$, we demonstrate that the
entire loop can be run with an open-weight model at a small performance cost
compared with Claude Sonnet 5~\citep{anthropic2026sonnet5}. \methodname{} also runs
with GPT-6.1 Terra~\citep{openai2026gpt61terra}, a proprietary model from a
different provider, with no other change to the harness. With every diagnosis agent,
\methodname{} still outperforms both Real and GDA* with the same $50$ real images
(Tab.~\ref{tab:performance_vs_real_images}). Sec.~\ref{sec:suppl_api_cost}
compares the API cost of the Claude Sonnet 5 and Qwen3.5-35B-A3B configurations.

\begin{table}[t]
\centering
\caption{Effect of the diagnosis agent $V_D$, with $50$ real images and
everything else fixed (prompt agent $V_P$ is Qwen3.5-35B-A3B in every row).
Values are mean $\pm$ std over classes and seeds, relative to the
\realbaseline baseline of each task. The Claude Sonnet 5 row is \methodname{}
in Tab.~\ref{tab:performance_vs_real_images}.}
\label{tab:diagnosis_agent}
\vspace{-6pt}
\setlength{\tabcolsep}{4pt}
\renewcommand{\arraystretch}{1.1}
\small
\begin{tabular}{l cc}
\toprule
\bf diagnosis agent $V_D$ & \bf det. & \bf seg. \\
\midrule
Claude Sonnet 5~\citep{anthropic2026sonnet5} (ours) & 101.9 $\pm$ 8.5 & 109.9 $\pm$ 10.8 \\
Qwen3.5-35B-A3B~\citep{qwen2026qwen35} & 98.8 $\pm$ 7.3 & 100.4 $\pm$ 15.5 \\
GPT-6.1 Terra~\citep{openai2026gpt61terra} & 92.2 $\pm$ 9.2 & 108.7 $\pm$ 11.1 \\
\bottomrule
\end{tabular}
\vspace{-1em}
\end{table}

\subsection{Scaling Synthetic Data with 500 Real Images}
\label{sec:suppl_syn_scaling_500}

Tab.~\ref{tab:perf_vs_syn_images_500} repeats the synthetic-data scaling
experiment of Fig.~\ref{fig:scaling_real_vs_synth} with $500$ instead of $50$
real images available for analysis and feedback, up to $4500$ generated
images. On detection and segmentation, \methodname{} outperforms GDA* at every
budget. On classification,
\methodname{} eventually overtakes GDA* from $3500$ images onward.
On classification, the student's probability for the correct class directly
identifies the hardest real images, and GDA* generates from rewritten captions
of those images, so a larger real set gives it more real scenes to build on
from the first iteration. \methodname{} instead reasons about which image
properties the student struggles with, which likely takes a few iterations.
Sec.~\ref{sec:suppl_real_saving} compares \methodname{} with $500$ and with
$50$ real images beyond $4500$ generated images.

\begin{table}[t]
\centering
\caption{Performance vs.\ the number of generated training images, with $500$
real images available for analysis and feedback (instead of the $50$ of
Fig.~\ref{fig:scaling_real_vs_synth}). Both methods train only on synthetic
data. Values are mean $\pm$ std.\ dev.\ over classes and seeds, relative to
the \realbaseline baseline of each task.}
\label{tab:perf_vs_syn_images_500}
\vspace{-6pt}
\setlength{\tabcolsep}{2pt}
\renewcommand{\arraystretch}{1.1}
\resizebox{\columnwidth}{!}{%
\begin{tabular}{c|l ccccc}
\toprule
& & \multicolumn{5}{c}{\bf \# generated training images} \\
\cmidrule(lr){3-7}
 & \bf method & \bf 500 & \bf 1500 & \bf 2500 & \bf 3500 & \bf 4500 \\
\midrule

\multirow[c]{2}{*}{\rotatebox[origin=c]{90}{\bf det.}}
& GDA* & \celltwo 68.8 $\pm$ 19.3 & \celltwo 82.1 $\pm$ 16.5 & \celltwo 89.4 $\pm$ 20.3 & \celltwo 97.9 $\pm$ 23.1 & \celltwo 98.6 $\pm$ 27.2 \\
& ours & \cellone 73.2 $\pm$ 18.2 & \cellone 101.3 $\pm$ 8.4 & \cellone 105.9 $\pm$ 5.7 & \cellone 110.7 $\pm$ 5.3 & \cellone 117.1 $\pm$ 3.7 \\
\midrule

\multirow[c]{2}{*}{\rotatebox[origin=c]{90}{\bf seg.}}
& GDA* & \celltwo 78.0 $\pm$ 7.9 & \celltwo 81.6 $\pm$ 6.0 & \celltwo 86.5 $\pm$ 6.7 & \celltwo 85.9 $\pm$ 1.0 & \celltwo 93.0 $\pm$ 3.2 \\
& ours & \cellone 98.0 $\pm$ 13.1 & \cellone 109.6 $\pm$ 10.1 & \cellone 117.4 $\pm$ 11.8 & \cellone 118.9 $\pm$ 10.7 & \cellone 118.3 $\pm$ 11.8 \\
\midrule

\multirow[c]{2}{*}{\rotatebox[origin=c]{90}{\bf cls.}}
& GDA* & \cellone 94.4 $\pm$ 1.9 & \cellone 96.1 $\pm$ 1.8 & \cellone 96.3 $\pm$ 0.4 & \celltwo 95.9 $\pm$ 1.2 & \celltwo 96.2 $\pm$ 0.9 \\
& ours & \celltwo 88.6 $\pm$ 0.9 & \celltwo 94.2 $\pm$ 0.6 & \celltwo 95.2 $\pm$ 1.1 & \cellone 96.1 $\pm$ 0.8 & \cellone 96.9 $\pm$ 0.5 \\

\bottomrule
\end{tabular}%
}
\vspace{-1em}
\end{table}

\subsection{Scaling the Real Baseline}
\label{sec:suppl_real_scaling}

\begin{figure}[t]
\centering
\includegraphics[width=\columnwidth]{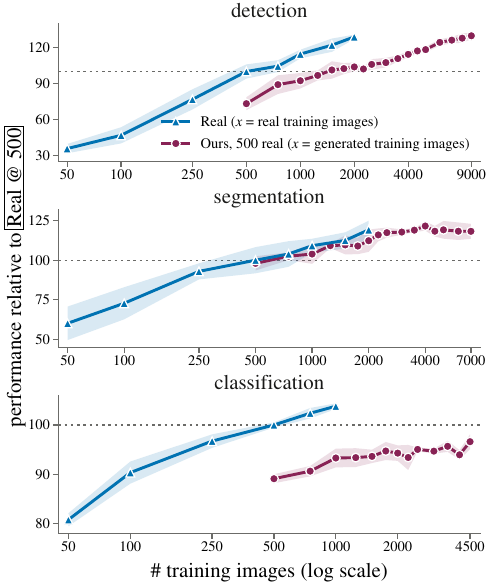}
\vspace{-1.5em}
\caption{\textbf{Adding real vs.\ generated training images.}
Real trains on real images only, and the $x$-axis counts them.
\methodname{} is given $500$ real images for analysis and feedback, never
trains on them, and the $x$-axis counts its generated training images (the
$500$-image run of Fig.~\ref{fig:scaling_budgets}). Both are relative to
\realbaseline{} on one $y$-axis, and the dotted line marks $100$. Lines show
the mean over classes and runs (Real: cross-validation folds), and shaded
bands the spread within each class. The $x$-axis is logarithmic.}
\label{fig:real_scaling}
\end{figure}

Fig.~\ref{fig:real_scaling} shows how the Real baseline scales with the
number of real training images, up to the most available for our target
classes. On the same $y$-axis, it shows \methodname{} with $500$ real images
available for analysis and feedback (Sec.~\ref{sec:suppl_syn_scaling_500}),
which instead scales the number of generated training images. We see
diminishing returns as we increase the number of real training images, similar
to synthetic data (Fig.~\ref{fig:scaling_real_vs_synth}). At the same number of
training images, real images give the better student. Generated images, however,
are not limited by the size of the real set. On detection and segmentation,
\methodname{} improves well past the $500$ real images it is given and reaches
the level of a student trained on $2000$ real images, at about $9000$
generated images for detection and $4000$ for segmentation. On classification,
it stays below \realbaseline{} up to $4500$ generated images.

\subsection{Adding Real Images to the Training Set}
\label{sec:suppl_real_mix}

We also run experiments that train the student on a mix of synthetic and real
images (Tab.~\ref{tab:real_mix}) for detection. We use $500$ real images for
validation and feedback, and add a separate set of real images to
\methodname{}'s synthetic training set. 
We show that \methodname{} can also be used to improve model performance when there are existing labeled datasets.

\begin{table}[t]
\centering
\caption{Detection performance when real images are added to \methodname{}'s
synthetic training set. Columns give the number of synthetic images generated
by \methodname{}, and rows the number of real images added to training. All
runs use a separate set of $500$ real images for validation and feedback.
$\Delta_{0\to500}$ is the gain from $0$ to $500$ real training images. Values
are mean $\pm$ std over classes and seeds, relative to the \realbaseline
baseline. \methodname{}'s synthetic data complements real training data:
adding real images helps at every synthetic budget, and $9000$ synthetic
images alone match $2500$ synthetic plus $500$ real images.}
\label{tab:real_mix}
\vspace{-6pt}
\setlength{\tabcolsep}{4pt}
\renewcommand{\arraystretch}{1.1}
\small
\begin{tabular}{c ccc}
\toprule
& \multicolumn{3}{c}{\bf \# synthetic images} \\
\cmidrule(lr){2-4}
\bf \# real & \bf 2500 & \bf 5000 & \bf 9000 \\
\midrule
0   & 105.9 $\pm$ 5.7 & 118.2 $\pm$ 2.5 & 129.7 $\pm$ 4.3 \\
50  & 110.4 $\pm$ 4.6 & 123.2 $\pm$ 1.8 & 133.1 $\pm$ 3.5 \\
100 & 115.3 $\pm$ 6.4 & 126.5 $\pm$ 5.5 & 135.9 $\pm$ 5.4 \\
250 & 121.9 $\pm$ 5.5 & 131.1 $\pm$ 5.1 & 138.6 $\pm$ 5.8 \\
500 & 129.1 $\pm$ 5.2 & 134.5 $\pm$ 6.5 & 141.3 $\pm$ 6.2 \\
\midrule
$\Delta_{0\to500}$ & +23.2 & +16.3 & +11.6 \\
\bottomrule
\end{tabular}
\end{table}

\subsection{Evolution of the Generated Data}
\label{sec:suppl_data_evolution}

\begin{figure}[t]
\begin{center}
\includegraphics[width=\columnwidth]{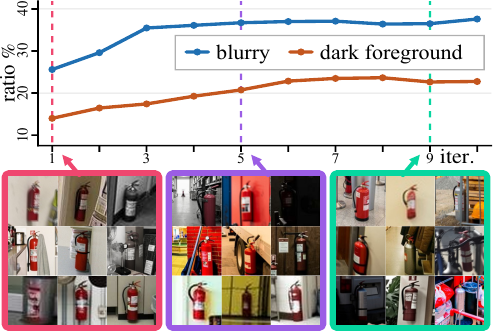}
\end{center}
\vspace{-1.5em}
\caption{
    \textbf{Evolution of agent-generated synthetic training data across
    iterations for the fire extinguisher detection task.} Top: the fraction of
    generated training images that are blurry (blue) and that contain a dark
    foreground (orange) at each iteration of our agentic loop. Bottom:
     images generated at iterations 1, 5, and 9.
    The chart shows that both properties increase steadily over the first few
    iterations before plateauing, as feedback-driven prompting steers generation
    toward the student's current failure modes. The same trends
    are visible in the images: later iterations contain noticeably more blurred
    extinguishers and more scenes with dark foregrounds, while background
    colors and settings also diversify.
}
\label{fig:data_evolution}
\end{figure}

Fig.~\ref{fig:data_evolution} shows how the generated data changes over the
iterations of one detection run.

\subsection{API Cost}
\label{sec:suppl_api_cost}

Tab.~\ref{tab:cost} compares the API cost of one run with Claude Sonnet 5 or
Qwen3.5-35B-A3B as the diagnosis agent $V_D$, at US list prices as of November
2026. Almost all of the cost comes from $V_D$, so Qwen3.5-35B-A3B makes a run
much cheaper, with a drop in performance mainly on segmentation
(Tab.~\ref{tab:diagnosis_agent}). In cost-constrained settings, \methodname{}
can therefore run with an open-weight diagnosis agent, trading a small drop in
performance for a much lower cost. Image generation, annotation, and training
run on local GPUs and are not included.

\begin{table}[t]
\centering
\caption{API cost in US dollars of one \methodname{} run ($10$ iterations,
$2{,}500$ generated images) with Claude Sonnet 5 or Qwen3.5-35B-A3B as the
diagnosis agent $V_D$. All other language-model calls, including the prompt
agent $V_P$, use Qwen3.5-35B-A3B in both columns. Values are averaged over
detection and segmentation. }
\label{tab:cost}
\vspace{-6pt}
\setlength{\tabcolsep}{4pt}
\renewcommand{\arraystretch}{1.1}
\small
\begin{tabular}{l cc}
\toprule
 & \bf Claude Sonnet 5 & \bf Qwen3.5 \\
\midrule
Diagnosis agent $V_D$ & \$9.77 & \$0.06 \\
Rest of pipeline      & \$0.31 & \$0.31 \\
\midrule
Total                 & \$10.08 & \$0.37 \\
\bottomrule
\end{tabular}
\vspace{-1em}
\end{table}

\subsection{Saving in Real Data with More Real Images}
\label{sec:suppl_real_saving}

\begin{figure}[t]
\centering
\includegraphics[width=\columnwidth]{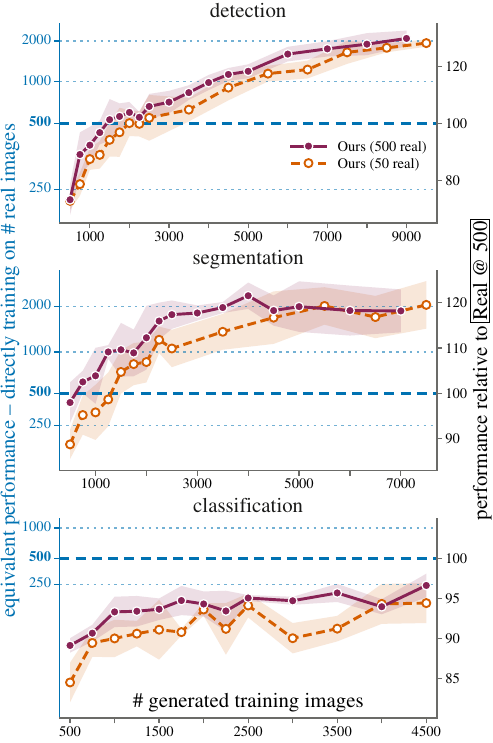}
\vspace{-1.5em}
\caption{\textbf{\methodname{} with $500$ vs.\ $50$ real images.}
Performance vs.\ the number of generated training images, with $500$ or $50$
real images available for analysis and feedback. Both runs train only on
synthetic data, and the $50$-image run is the one in
Fig.~\ref{fig:scaling_real_vs_synth}. Performance is relative to
\realbaseline{}, and the left axis shows the number of real images needed to
achieve the same performance.}
\label{fig:scaling_budgets}
\end{figure}

Fig.~\ref{fig:scaling_budgets} compares \methodname{} with $500$ and with $50$
real images available for analysis and feedback, as the number of generated
images grows. The extra real images help most at small budgets, and the two
curves come close as more images are generated. As a result, the saving in real
data shrinks as the real set grows. With $50$ real images, \methodname{}
matches a student trained on $2000$ real images on detection and segmentation,
$40\times$ as many as the agent is given (Fig.~\ref{fig:scaling_real_vs_synth}).
With $500$ real images, it reaches the same level with fewer generated images but 
does not significantly exceed the performance of a student trained on $2000$ real images. 
This represents a saving of about $4\times$.

We think two factors explain this. First, the Real baseline itself
shows diminishing returns. On detection and segmentation, its curve already
flattens toward $2000$ real images (Fig.~\ref{fig:real_scaling}). 
At this level,
more training data, whether real or generated, improves the student only marginally. 
Second, the agent can control the generation process only through prompting a frozen generator.
A larger real set lets the agent describe the target domain and the student's
failures more precisely, but the remaining failures 
are likely more difficult scenarios that the generator cannot render
(Sec.~\ref{sec:suppl_assumptions}). 
As mentioned in Sec.~\ref{sec:conclusion}, stronger generators and more direct control
over generation  might let the agent make better use
of a larger real set.

Additionally, the quantifiable savings are limited by how many available images we can use to scale the Real baseline. 
Our detection and segmentation classes have at most $2000$ real training images
available, so $4\times$ is the largest saving we can measure with $500$ real
images, and $40\times$ the largest with $50$. Since the Real baseline already
flattens toward $2000$ images (Fig.~\ref{fig:real_scaling}), a small further
gain would correspond to many more real images. On detection, \methodname{} is
still improving at the largest budget (Fig.~\ref{fig:scaling_budgets}), so the
actual saving with more generated images could be higher.

\section{Experimental Setup}
\label{sec:suppl_setup}

\subsection{Tasks, Datasets, and Target Classes}
\label{sec:suppl_classes}

For detection, we use three classes from Objects365~\citep{shao2019objects365}:
fire extinguisher, helicopter, and saxophone. For segmentation, we use three
classes from ADE20K~\citep{zhou2017ade20k}: chair, lamp, and painting. Each of
these six classes is a separate single-class task. For classification, we use
ten breeds from Oxford-IIIT Pet~\citep{parkhi2012pets} as one 10-way task:
Abyssinian, American Bulldog, Bengal, Birman, Bombay, Havanese, Maine Coon,
Russian Blue, Shiba Inu, and Sphynx.

We chose these classes by three criteria. First, classes must not be in the
student's pretraining dataset. The detection student is pretrained on
COCO~\citep{lin2014coco}, the segmentation student on
Cityscapes~\citep{cordts2016cityscapes}, and the classification student on
ImageNet-1k~\citep{deng2009imagenet}.
Second, for detection and segmentation, we considered only classes with $3000$
or more images that contain the class, enough for a real pool of up to $2000$
images and a held-out test set. Many classes that are not in the pretraining
datasets have fewer. Oxford-IIIT Pet has about $200$ images per breed, half of
them in its official test split, so the real training pool for classification
is limited to about $100$ images per breed, or $1000$ in total.
Third, we chose classes that differ from each other. They span different object
scales, and we avoided classes that are very close to each other, such as chair
and couch.

\subsection{Annotator Accuracy}
\label{sec:suppl_annotator_accuracy}

\begin{center}
\setlength{\tabcolsep}{4pt}
\small
\begin{tabular}{c|l c}
\toprule
\bf Task & \bf Annotator & \bf Avg.\ score \\
\midrule
Det. & Grounding-DINO & 54.6 $\pm$ 2.2 mAP \\
Seg. & SAM 3 & 74.0 $\pm$ 3.1 mIoU \\
Cls. & DINOv3-B & 99.2 $\pm$ 0.2 Acc. \\
\bottomrule
\end{tabular}
\end{center}

We score each annotator's labels on the real test images against the
datasets' own annotations (Objects365 boxes, ADE20K masks, and Oxford-IIIT Pet
labels). We report mAP@50:95 for detection, foreground mIoU for segmentation,
and top-1 accuracy for classification, as mean $\pm$ std over the three
classes (for classification, over the four probes trained on the $50$- to
$500$-image pools). The classification annotator is nearly perfect, but the
detection and segmentation annotators are far from it. Every student learns
from the annotator's labels, so scoring against the datasets' annotations
would penalize every method for the annotator's errors and mix the
annotator's accuracy into the comparison between methods. We therefore label
the test sets with the annotator as well and score all methods against its
labels (Sec.~\ref{sec:experiments}).

\subsection{Real Pool, Splits, and Test Sets}
\label{sec:suppl_splits}

All real pools, including $\mathcal{R}$ and the Real baseline's data, come from
each dataset's training split. The test set comes from its validation split
(for Oxford-IIIT Pet, its official test split), so the two never overlap.

\textbf{Real pools.} For detection and segmentation, a pool of $N$ real images
holds $N$ images that contain the target class and $3N$ that do not. No
method trains on the images without the class. They are used only for
validation and, for \methodname{}, feedback.
The pools of $50$, $100$, $250$, $500$, and $1000$ images are nested. For
classification, each pool has $N/10$ images per breed, drawn independently for
each $N$.

\textbf{Test sets.} 
For detection and segmentation, the test set has $N$ images that contain the 
target class and about $3N$ that do not. We use $N=500$ when the dataset's 
validation split has enough such images, and all of them otherwise:
$N=236$ for helicopter and $N=303$ to $320$ for the segmentation classes. 
For classification, the test set is the official test split of the ten breeds, 986 images.

\textbf{Seeds.} The three seeds change generation and training. The real pools
and test sets are the same for every seed.

\textbf{Real baseline.} For each pool size, we run standard 5-fold
cross-validation on the pool and report the mean over the five folds. 
Each fold trains only on the images that contain the target class.

\subsection{Metrics}
\label{sec:suppl_metrics}

We use standard metrics, computed on the held-out test set of each target
class (Sec.~\ref{sec:suppl_splits}). For detection, we report COCO
mAP@50:95~\citep{lin2014coco}, computed with the official COCO evaluation code;
since each detection task has a single class, this is that class's AP. For
segmentation, we report the foreground IoU as computed by
Ultralytics~\citep{jocher2026yolo26}, pooled over all pixels of the test set.
For classification, we report the average per-class accuracy, the standard
metric for Oxford-IIIT Pet~\citep{parkhi2012pets}: the fraction of each breed's
test images classified correctly, averaged over the $10$ breeds.

\subsection{Evaluation Protocol}
\label{sec:suppl_protocol}

Every student is trained with early stopping on the validation score: training
stops once the validation score has not improved for $50$ epochs, and we
evaluate the weights from the epoch with the best validation score. The one
exception is the runs with $500$ real images beyond $4000$ generated images
(Sec.~\ref{sec:suppl_syn_scaling_500}): for every class except helicopter,
their patience is $200{,}000$ divided by the number of training images, e.g.,
$22$ epochs at $9000$ images. For
\methodname{}, GDA*, and the ablations, the validation set is the real set
$\mathcal{R}$, and we evaluate the student of the final iteration, $S_T$ with
$T=10$, rather than the iteration that performs best on $\mathcal{R}$. We
report mean $\pm$ std over target classes and three seeds. The Real baseline
has no generation loop; it is trained with the same early stopping on each of
its five folds (Sec.~\ref{sec:baselines}), and we average over folds instead of
seeds. The defect-detection application is the one exception to this protocol
(Sec.~\ref{sec:suppl_inspection}).

\section{Application: Defect Detection}
\label{sec:suppl_inspection}

This section gives the setup behind Sec.~\ref{sec:inspection} and
Tab.~\ref{tab:visa_lowshot}. It differs from the main experiments
(Sec.~\ref{sec:suppl_protocol}) in its labels, its use of real images, its
models, and its feedback. Other settings match the detection experiments.

\textbf{Data.}
We use the Macaroni1 category of VisA~\citep{zou2022spot}, with $1{,}000$
normal and $100$ defective images in six defect types, as a single-class
detection task. We convert VisA's pixel masks into one box per physical defect
by merging nearby mask fragments. All real images carry these dataset labels
rather than labels from an annotator $A$. A fixed test set of $500$ normal and
$50$ defective images is used only for evaluation. From the remaining images,
each run draws a budget of $N\in\{5,10,25\}$ defective and $10N$ normal images,
the $55$, $110$, and $275$ real images of Tab.~\ref{tab:visa_lowshot}.

\textbf{Use of the real images.}
\methodname{} edits $8N$ of the normal images and also trains on them
unedited. The remaining $N$ defective and $2N$ normal images form the real set
$\mathcal{R}$, used only for feedback and checkpoint selection, so no real
defective image is trained on. Real trains on the whole budget, and ours + real
trains on \methodname{}'s final training set plus the rest of the budget.
Since these two train on every real image of the budget, they select their
checkpoints on a separate held-out set of $25$ defective and $250$ normal
images outside every budget.

\textbf{Generation.}
\methodname{} runs $5$ iterations of $200$ generated images, and we report the
student of the last iteration. In each iteration, the prompt agent writes a
plan whose entries give a defect type, a description, a mask shape and size,
and a number of images. The generator inpaints each defect inside a mask on a
real normal image, and the label is the box around the pixels that changed.
Edits that change nothing are discarded. The initial mask sizes were set from
the boxes of all Macaroni1 defects, including those of the test set. The
generator is FLUX~3 Image Klein~\citep{bfl2026flux3klein}, because FLUX.2
[klein]~\citep{bfl2026flux2klein} often failed to render subtle defects such
as similar-color spots, scratches, and cracks. Claude
Opus~5~\citep{anthropic2026opus5} serves as both agents, and the student is a
COCO-pretrained YOLO26n~\citep{jocher2026yolo26}.

\textbf{Feedback.}
Feedback is organized by the six defect types instead of the property set
$\Phi$. The diagnosis agent receives the student's recall on $\mathcal{R}$ for
each type and its false positives on normal images, sheets of the real defects it
missed and of its false positives, sheets of generated and real defects of each
type, and what the previous iteration set out to change.

\textbf{Zero-shot detectors.}
Each zero-shot model receives a test image with a prompt that names the six
VisA defect types and returns boxes with confidences, which rank the boxes for
AP. They are scored on the same test set as the students.

\textbf{Metric.}
We report AP$_{50}$ rather than AP@[.5:.95]. Cracks and scratches are thin and
often run diagonally across a piece, so their boxes consist mostly of intact
pasta, and the overlap with a prediction is noisy at strict IoU thresholds.

\section{Discussion and Assumptions}
\label{sec:suppl_discussion}

\subsection{Sample Efficiency of Synthetic Data}
\label{sec:suppl_sample_efficiency}
Our results show that \methodname{} can reduce the amount of annotated
target-domain data needed to achieve strong downstream performance.
Still, real images remain more sample-efficient: matching their performance
requires a larger synthetic training set (Figs.~\ref{fig:scaling_real_vs_synth}
and~\ref{fig:real_synth_heatmap}, with the Real baseline's own scaling in
Sec.~\ref{sec:suppl_real_scaling}).
However, compute scales
more easily than manually capturing and annotating data in the target domain.
The method trades additional computation and a larger training set for reduced
dependence on real-data collection.
We expect the sample efficiency of synthetic data to improve as more capable
agents better diagnose student failures and translate those diagnoses into
targeted training examples, and as generators follow their prompts more
reliably.
Expanding the agent's action space to include more direct control over
generation, image-level edits and augmentation, and the training recipe
(Sec.~\ref{sec:conclusion}) would also let it act on its diagnoses more
precisely.

\subsection{Agent Context and Memory}
\label{sec:suppl_context}

The agents' context does not grow with the size of the real set or of the
synthetic pool. The images are not directly given to the diagnosis agent $V_D$. 
$V_D$ only sees aggregated statistics over the fixed
property set $\Phi$ (model and distribution feedback), whose size depends on
$\Phi$ rather than on the number of images.
Across iterations, $V_D$ keeps one short memory entry per past iteration,
recording what it asked for and whether it worked
(Sec.~\ref{sec:suppl_diagnose}), and it also receives its own previous
feedback. This memory grows by one entry per iteration, not with the number
of images.
This means that a larger
real set reaches the agent only as more precise statistics and a different
choice of failure cases, which may explain part of why the saving in real data
shrinks as the real set grows (Sec.~\ref{sec:suppl_real_saving}).

\subsection{Assumptions and Failure Cases}
\label{sec:suppl_assumptions}

\textbf{The generator can depict the target domain.}
\methodname{} assumes that the generator can render images that resemble the
target domain, so that the agent only has to decide what to generate.
When this assumption does not hold, other ways of producing images can replace
generating complete images.
In the defect-detection application (Sec.~\ref{sec:inspection}),
\methodname{} instead locally edits real normal images, preserving the product
and scene while synthesizing only the rare defect.

\textbf{The annotator labels the generated images correctly.}
\methodname{} also assumes that the annotator labels the generated images
correctly.
The detection and segmentation annotators are far from perfect even on real
images (Sec.~\ref{sec:suppl_annotator_accuracy}), and for some tasks, such as
defect detection, even strong foundation models are unreliable annotators
(Tab.~\ref{tab:visa_lowshot}, right).
In such cases, \methodname{} can produce labeled images by construction, as in
Sec.~\ref{sec:inspection}: the generator inpaints a defect inside a given mask,
and the box label is drawn around the changed pixels, so no annotator is
needed.

\textbf{Failure cases.}
Most of the failures we observe come from the generator.
It often struggles with instruction following on complex prompts that combine several
conditions, such as descriptions of multiple objects, specific relative placements, and complex lighting effects.
For example, we notice that \methodname{} struggles often with generating occlusions. 
Although \methodname{}'s images show more natural occlusions than GDA*'s
(Fig.~\ref{fig:synth_real_gap}), the generator often does not render a
requested occlusion properly.
While the agent can adjust its prompts in the
next iteration, it cannot make a frozen generator render what it cannot
depict.
Stronger generators, or more direct control over generation
(Sec.~\ref{sec:conclusion}), would reduce these failures.

\end{document}